\PassOptionsToPackage{cleveref}{jmlrutils}
\PassOptionsToPackage{capitalise,noabbrev,nameinlink}{cleveref}
\documentclass[12pt, cleveref]{jmlr}
\jmlrproceedings{}{}
\jmlryear{2027}
\ifdefined\XeTeXversion\usepackage[T1]{fontenc}\fi
\usepackage{times}
\usepackage{booktabs,microtype,mathtools}
\usepackage{xurl}
\crefname{lemma}{Lemma}{Lemmas}
\crefname{corollary}{Corollary}{Corollaries}
\crefname{proposition}{Proposition}{Propositions}
\crefname{definition}{Definition}{Definitions}
\crefname{appendix}{Appendix}{Appendices}
\Crefname{appendix}{Appendix}{Appendices}
\DontPrintSemicolon
\LinesNumbered
\SetAlgoNoEnd
\SetAlFnt{\small}
\usepackage{tcolorbox}
\newcommand{\A}{\mathcal A}
\newcommand{\E}{\mathbb E}
\DeclareMathOperator{\rad}{rad}
\newcommand{\para}[1]{\noindent\textbf{#1}}
\newtheorem*{proofsketch}{Proof sketch}
\hypersetup{pdfauthor={Anonymous Authors},pdftitle={The Price of Recovery in Linear Bandits under Predictable Drift}}
\title[The Price of Recovery in Linear Bandits]{The Price of Recovery in Linear Bandits under Predictable Drift}
\author[Do and Nguyen]{%
\Name[N.T. Do]{Do Ngoc Tuan} \Email{tuan.dongoc@phenikaa-uni.edu.vn}\\
\addr Phenikaa School of Information Technology, Phenikaa University, Hanoi 12116, Vietnam
\AND
\Name[D.H. Nguyen]{Nguyen Duc Hai} \Email{duchai001@e.ntu.edu.sg}\\
\addr College of Computing and Data Science, Nanyang Technological University, Singapore%
}
\begin{document}
\raggedbottom
\maketitle
\begin{abstract}
A bandit learner that has identified the best arm must keep sampling other arms if the best arm may change. We determine the regret cost of this sampling in linear bandits with $K$ arms in $\mathbb R^d$, where an adversary sees the sampling distribution before choosing each loss. We prove that on some stationary instances, every learner with worst-case regret $T^{1/2+o(1)}$ has regret of order at least $\log K$ times the asymptotic lower bound for stationary losses. This answers a question of \citet{zhaoTan2026} in the negative and shows that the factor $\log K$ in their upper bound is necessary. For drifting losses, suppose that one arm beats every other by $m$ times their distance, up to a total expected shortfall $B$. For $K=2d$, small $m$ and large $T$, we prove that the minimax regret is of order $\frac{d}{m^2}\log T+\sqrt{d\min\{T,B/m\}}.$ Moreover, an algorithm that samples at random times achieves this rate without knowing the arm, $m$ and $B$. 
\end{abstract}
\section{Introduction}\label{sec:1}
In a linear bandit with $K$ arms in $\mathbb{R}^{d}$, it is obvious that a learner that has identified the best arm can play it in every remaining round if the losses are stationary. Otherwise, if the losses may drift, the learner must keep sampling other arms to find out whether one of them has become better. These samples cost regret even when no change occurs. This brings us to two important questions. 
\begin{tcolorbox}
\begin{itemize}
    \item[(i)] \emph{How much regret does protection against drift add on stationary losses?}
    \item[(ii)] \emph{How does regret grow with the amount of loss drift?}
\end{itemize}
\end{tcolorbox}
Here, regret is measured against the
best fixed arm. The drift is, in fact, predictable: an adversary chooses each loss vector from the past and the
learner's current sampling distribution, before the arm is drawn.

\para{The price of a worst-case guarantee.} For stationary losses with Gaussian feedback, the
asymptotic lower bound given by \citet{lattimore2017} is $\mathcal{G}^*\log T$. Here $\mathcal{G}^*$ is the least regret, per unit of $\log T$, of sampling enough to distinguish the best arm from each other arm. \citet{zhaoTan2026} attain $O(\mathcal{G}^*\log K\log T)$ on stationary losses together with worst-case regret $O(\sqrt{dT\log K})$. They investigate whether an algorithm with a worst-case guarantee can attain $\Theta(\mathcal{G}^*\log T)$. Our Theorem~\ref{res:14} answers this question in the negative: on some sets of $K$ arms with a stationary law, every policy with worst-case regret $T^{1/2+o(1)}$ has regret $\Omega(\mathcal{G}^*\log K\log T)$. Thus, the factor $\log K$ in their bound is necessary. We prove this by introducing an adversary, which makes a randomly drawn arm optimal and chooses the losses so that the
feedback, averaged over this hidden arm, keeps its stationary distribution. To avoid large regret, the
learner must collect information of order $\log K$ about the hidden arm. Our stationary bound only
requires each arm to be compared with the best one.

\para{Measuring drift.} Regret bounds for corrupted losses, and bounds that cover stationary and
adversarial losses with one algorithm, use the total deviation $C_{T}$ from a reference loss \citep{lee2021,bogunovic2021,he2022,kong2023,itoTakemura2023a,itoTakemura2023b,dann2023}. However, this quantity can grow linearly in $T$ while the same arm stays best. Consider the case on the square $\{\pm1\}^{2}$: we alternate the losses $(1/2,1/4)$ and $(1/4,1/2)$ on it. It can be seen that the arm $(-1,-1)$ is optimal in every round, and each pair of rounds contributes at least $1/2$ to the deviation from any fixed loss.

Thus, in this work, we do it differently by measuring drift using the advantage that the best arm loses. Let $x^*$ uniquely minimize a reference
loss with gaps $\Delta_{a}$, and let $\|\cdot\|_{\A,*}$ be the norm whose unit ball is the convex hull of the arms and their negatives. The margin $\rho=\min_{a\ne x^*}\Delta_a/\|a-x^*\|_{\A,*}$ equals the distance from the reference loss to the nearest loss that changes the best arm (Lemma~\ref{res:3}). A vertex $v$ of the convex hull of the arms is \emph{protected} at margin $m$ if, in every round, its loss is below
that of each arm $a$ by at least $m\| a-v\|_{\A,*}$. The \emph{cone deficit} $B_{T}(v,m)$ is the expected sum over
rounds of the shortfall below $m$, and an \emph{excursion} is a period with positive shortfall. The deficit
satisfies $B_{T}(x^*,\rho/2)\le\E[C_{T}]$ and equals zero on the square at $m=1/4$.

\para{Minimax regret under drift.} For $K=2d$ arms, $m\le1/32$ and a vertex $v$ with $B_{T}(v,m)\le b$,
Theorem~\ref{res:1} bounds the minimax regret over action sets and predictable losses at every horizon. For
$T\ge(d/m^{4})^{2}$ its order is $\frac d{m^2}\log T+\sqrt{d\min\{T,b/m\}}.$ One algorithm attains this rate with $v$, $m$ and $b$ unknown. The first term is the cost of identifying a protected vertex, which is already forced by stationary losses (Lemma~\ref{res:7}). The second term is the cost of excursions. For general $K$, the coefficient of $\log T$ in our upper bound contains a factor $\max\{1,\log(r/d)\}$ at a vertex with $r$ edges. Proposition~\ref{res:13} gives stationary instances on which
this factor is necessary for every policy that, with the action set and $m$ fixed, has regret $O(\log T+ \sqrt{B_{T}(v,m)})$ at every vertex $v$.

\para{Algorithms.} If $v$ is protected, the average loss over any set of rounds has margin at least $m$ at $v$.
Therefore, a learner that samples until a confidence interval separates its leading arm from the others  identifies $v$ with high probability (Proposition~\ref{res:6}). On a two-arm example, an adversary that predicts
the sampling rounds and changes the losses only there forces linear regret with $C_{T}=O(\log T)$
(Proposition~\ref{res:8}). Sampling at random times hides these rounds, and the cost of drift becomes
$O(B_{T}/m)$ (Proposition~\ref{res:9}). Our final algorithm reduces this cost to order $\sqrt{B_{T}/m}$ for a fixed action
set (Proposition~\ref{res:11}). It keeps a score for each edge of the convex hull and samples less often as
the scores of its leading arm grow. A weighted sum of scores bounds the total regret of the other
rounds by a constant. In the sampling rounds, a bandit algorithm chooses most of the arms, so $N$
such rounds cost order $\sqrt{N}$.

\begin{table}[tb]
\caption{Regret guarantees up to universal constants. The first term is the bound at zero budget, and the second is the cost of drift. Here, $g_{av}=\|a-v\|_{\A,*}$, $C$ bounds the total deviation from a reference loss, $\delta_t$ and $B_T=B_T(v,m)$ are the cone deficits in \eqref{eq:3}, $U_T$ is the exposure in Definition~\ref{res:5}, $r_v$ is the degree of $v$, $\bar p_v=\max\{1,\log r_v\}$, $n_b$ is as in Theorem~\ref{res:1} with $b=B_T$, and $F,C_v$ are defined in Proposition~\ref{res:11}. In the corruption row, $\rho$ is the margin \eqref{eq:5} of the reference loss at its minimizer $x^*$, and $C_T^\rho\le C_T$ counts only the corruption beyond $\rho/2$ in each round (Lemma~\ref{res:excess}). $\mathcal G^*$ is the stationary benchmark in \eqref{eq:9}. The row for information-acquisition follow-the-regularized-leader (IA-FTRL) omits an additive term independent of $T$ and $C$, and $\Lambda=\sqrt{d\log K}\,\Delta_{\min}^{-129/256}$ with $\Delta_{\min}$ the smallest gap.}\label{tab:1}
\centering \scriptsize
\setlength{\tabcolsep}{3pt}
\resizebox{\linewidth}{!}{%
\begin{tabular}{@{}llll@{}}
\toprule
Method & Zero-budget term & Drift term & Budget\\
\midrule
Sum over arms \citep{zimmert2021} & $\mathcal S=\sum_{a\ne v}\frac{\log T}{mg_{av}}$ & $\sqrt{B_T\mathcal S}$ & $B_T$\\
IA-FTRL \citep{zhaoTan2026} & $\mathcal G^*\log K\log T$ & $\Lambda\sqrt C$ & $C$\\
Certificate (Proposition~\ref{res:6}) & $dm^{-2}\log(KT)$ & $U_T+\sum_t(\delta_t-m)_+$ & $U_T,\delta_t$\\
Private comparisons (Proposition~\ref{res:9}) & $(d+\min\{r_v,d\bar p_v\})m^{-2}\log(KT)$ & $B_T/m$ & $B_T$\\
Active recovery (Proposition~\ref{res:11}) & $C_v/m^2$ & $\sqrt{FB_T/m}$ & $B_T$\\
\quad under corruption (Corollary~\ref{res:corruption}) & $C_{x^*}/\rho^2$ & $\sqrt{F\,\E[C_T^\rho]/\rho}$ & $C_T^\rho$\\
\midrule
Lower (Lemma~\ref{res:7} and Proposition~\ref{res:12}) & $dm^{-2}\log T$ & $\min\{n_b,\sqrt{Fn_b}\}$ & $B_T$\\
\quad with recovery (Proposition~\ref{res:13}) & $dm^{-2}\max\{1,\log(r_v/d)\}\log T$ &&\\
\quad with regret $T^{1/2+o(1)}$ (Theorem~\ref{res:14}) & $\mathcal G^*\log K\log T$ &&\\
\bottomrule
\end{tabular}}
\end{table}

\para{Comparison with prior bounds.} Table~\ref{tab:1} lists the guarantees provided by previous work, compared to ours. The bounds of \citet{zimmert2021} and \citet{masoudian2021} allow adaptive losses and sum one reciprocal gap per arm,
so they diverge as two arms merge. Moreover, they extend to our setting: $R_{T}\ge m\sum_{t\le T}\sum_{a\ne v}g_{av}\E[\pi_{t}(a)]- 2B_{T}(v,m)$ under sampling laws $\pi_{t}$, and their argument gives $O(\mathcal{S}+\sqrt{B_{T}\mathcal{S}})$ with $\mathcal{S}$ as in the table.
The drift term of Proposition~\ref{res:11} contains neither $\log T$ nor the individual distances $g_{av}$. Up to
logarithmic factors, our zero-budget term is smaller than $\mathcal{S}$ once $\sum_{a\ne v}g^{-1}_{av}$ exceeds $d/m$, which
happens for large $K$ or merging arms. The factor $m^{-2}$ comes from sets with an arm at distance
$g_{av}=\Theta(m)$ from the best arm, where the gap is $\Theta(m^{2})$. When all $g_{av}$ are bounded below by a
constant, as for $\{0,e_{1},\ldots,e_{d}\}$ with $e_{i}$ the coordinate vectors, $\mathcal{S}=O(dm^{-1}\log T)$ for $K=O(d)$.
The stationary benchmark satisfies $\mathcal{G}^*\le2d\Delta_{\max}/\rho^{2}$, where $\Delta_{\max}$ is the largest gap (Proposition~\ref{res:15}).
Our algorithm combines random sampling times, related to randomized sampling within epochs
\citep{gupta2019}, with the regularizer and dimension-dependent analysis of \citet{itoMinimax2024}. Other
work studies adaptive rates for follow-the-regularized-leader \citep{ito2024}, perturbation methods
\citep{levy2026} and curved action sets \citep{zhang2025}.
\section{Model and Main Results}\label{sec:2}
\textbf{Learning model.} We consider a bandit problem with horizon $T$ and a finite set $\A\subset \mathbb{R}^{d}$ of $K$ arms that spans $\mathbb R^d$ with full-dimensional convex hull $\operatorname{conv}(\A)$. We assume that the learner knows this information. In round $t$, it chooses a sampling law $\pi_{t}$ on $\A$. Then, the environment chooses a loss vector $\ell_{t}\in\mathbb{R}^{d}$. The learner draws $x_{t}\sim\pi_{t}$ with fresh randomness
and observes $y_{t}\in[-1,1]$ with
\begin{equation}\label{eq:1}
  \E[y_t\mid\mathcal F_{t-1},x_t]=\langle x_t,\ell_t\rangle.
\end{equation}
Here, $\mathcal{F}_{t-1}$ contains the history before round $t$, the learner's state and $\pi_{t}$. Losses are predictable: $\ell_{t}$
is $\mathcal{F}_{t-1}$-measurable, so it can react to $\pi_{t}$ and is fixed before $x_{t}$ is drawn. They are oblivious if fixed
before the first round, and feedback is binary if $y_{t}\in\{-1,1\}$. We write $\E_{t}[\cdot]=\E[\cdot|\mathcal{F}_{t-1}]$ and $\log$ for
the natural logarithm.

\para{Comparisons between arms.} The action norm is $\|\ell\|_{\A}=\max_{a\in\A}|\langle a,\ell\rangle|$, and $\|\ell_{t}\|_{\A}\le1$. Its
dual is the \emph{atomic gauge} \citep{chandrasekaran2012} $  \|u\|_{\A,*}=\min\left\{\sum_a|\omega_a|:u=\sum_a\omega_a a\right\}.$ Sampling arm $a$ with probability $|\omega_{a}|/\| u\|_{\A,*}$ and signing the feedback by $\omega_{a}$ estimates the contrast
$\langle u,\ell_{t}\rangle/\| u\|_{\A,*}$ without bias from one bounded observation. Thus, the gauge is the natural scale for
comparing two arms. Every arm has gauge at most one, meaning that $g_{av}:=\| a-v\|_{\A,*}\le2$.

\para{Regret, vertices and design.} We measure the regret against the best fixed arm in expectation, using
\begin{equation} \label{eq:2}
    R_T=\max_{a\in\A}\E\left[\sum_{t=1}^T\langle x_t-a,\ell_t\rangle\right].
\end{equation}
The degree $r_{v}$ of a vertex $v$ is the number of edges of $\operatorname{conv}(\A)$ at $v$, and $v$ is simple if $r_{v}=d$.
A G-optimal design $\pi_{G}$ on $\A$ has second moment $V_{G}=\sum_{a}\pi_{G}(a)aa^{\top}$ and $\max_{a}a^{\top}V^{-1}_{G}a=d$
\citep{kiefer1960}. A draw $x_{t}\sim\pi_{G}$ gives the unbiased estimate $V^{-1}_{G}x_{t}y_{t}$ of $\ell_{t}$, whose
normalized contrasts have variance at most $d$ (Lemma~\ref{res:16}). Therefore, an average of $n$ draws resolves contrasts of order $\sqrt{d/n}$.

\para{Cone deficit.} For a fixed vertex $v$ and $m\in(0,1]$, define the per-round deficit and its expected budget by
\begin{equation}\label{eq:3}
  \delta_t=\max_{a\ne v}\left(m-\frac{\langle a-v,\ell_t\rangle}{g_{av}}\right)_+,\qquad B_T(v,m)=\E\left[\sum_{t=1}^T\delta_t\right],
\end{equation}
respectively, where $m$ is the signal strength in favor of $v$, and $\delta_{t}$ is the signal missing in round $t$. A loss minimized by $v$ with smallest normalized gap below $m$ has positive deficit. Next, we present our main claim regarding the minimax regret. 

\begin{theorem}[Minimax regret]\label{res:1}
Let $d\ge2$, $K=2d$, $0<m\le1/32$, $b\ge0$, $T\ge1$ and $n_{b}= \lfloor\min\{T,b/m\}\rfloor$. Take the infimum over policies given the action set and $T$, and the supremum over full-dimensional $K$-arm sets and predictable laws admitting a vertex $v$ with $B_{T}(v,m)\le b$. There exist universal constants $c_{1},c_{2}>0$ such that
\begin{equation}\label{eq:4}
  \begin{aligned}c_1\left[\frac d{m^2}\log\left(1+\frac{Tm^4}d\right)+\min\{n_b,\sqrt{dn_b}\}\right]&\le\inf_{\text{policies}}\sup_{\text{sets, laws}}R_T\\&\le c_2\left[\frac d{m^2}\log(dT)+\sqrt{d\min\{T,b/m\}}\right].\end{aligned}
\end{equation}
The budget is evaluated under the policy and law in question. The same bounds hold if the law must
respect the budget for every policy. Algorithm~\ref{alg:3} attains the upper bound without knowing $v,m,b$.
The lower bound holds even if $v$ is simple, $m,b$ are supplied and the losses are oblivious with binary
feedback.
\end{theorem}

\begin{corollary}[Long horizons]\label{res:2}
If $T\ge(d/m^{4})^{2}$, both sides of \eqref{eq:4} are of order $\frac d{m^2}\log T+\sqrt{d\min\{T,b/m\}}.$
\end{corollary}

\para{Reading the rate.} Resolving a signal $m$ with error probability $1/T$ takes order $dm^{-2}\log T$
samples, which gives the first term. The budget lets the environment suppress the signal for about $n_{b}$
rounds. A contrast of order $\sqrt{d/n_{b}}$ is undetectable over that time, costing $\sqrt{dn_{b}}$. At horizons
$T\le d/m^4$ the margin cannot be resolved, and the minimax regret is of order $\min\{T,\sqrt{dT}\}$ for every
budget (Corollary~\ref{res:horizon} in Appendix~\ref{sec:D.4}).

\para{Reference losses and margin.} Comparisons with prior work use a reference loss $\theta$ and the
total corruption $C_{T}=\sum_{t\le T}\|\ell_{t}-\theta\|_{\A}$. Corruption is linear in the action, as done by \citet{lee2021,itoTakemura2023a,itoTakemura2023b}. Another line of work studies corruption without linear structure
\citep{lykouris2018,bogunovic2021,he2022,kong2023}. When $\theta$ has a unique minimizer $x^*$, we define $\Delta_{a}=\langle a-x^*,\theta\rangle$, with extrema $\Delta_{\min}$ and $\Delta_{\max}$ over $a\ne x^*$.

\begin{lemma}[Margin]\label{res:3}
Let $\theta$ have unique minimizer $x^*$ over $\A$. Then
\begin{equation}\label{eq:5}
  \rho:=\min_{a\ne x^*}\frac{\Delta_a}{\|a-x^*\|_{\A,*}}=\inf\{\|\theta'-\theta\|_{\A}:x^*\text{ is not the unique minimizer of }\theta'\}.
\end{equation}
If $\|\ell_{t}-\theta\|_{\A}\le\rho-m$ with $0<m\le\rho$, then $\langle a-x^*,\ell_{t}\rangle\ge m\| a-x^*\|_{\A,*}$ for every arm $a$.
\end{lemma}
The proof is norm duality (Appendix~\ref{sec:A.1}). Statistically, $\rho$ is the distance from $\theta$ to the nearest
parameter that changes the best arm. It is the sharpness modulus of \citet[Definition~2.1]{zhaoTan2026} on a polytope. Corruption of size $\rho-m$ in every round preserves margin $m$ while $C_{T}$ grows
linearly. Only corruption beyond $\rho/2$ in a round enters the budget $B_{T}(x^*,\rho/2)$. Hence, for $K=2d$ and long
horizons, corruption $C$ adds regret of order $\sqrt{d\min\{T,C/\rho\}}$, and this is optimal
(Corollary~\ref{res:corruption} in Appendix~\ref{sec:D.5}).

\para{Running example.} In explicit action sets, let $e_i$ denote a standard coordinate vector. We consider the following example:

\begin{example}
Take
$\A=\{e_{1},e_{2},(1-\epsilon,2\epsilon)\}$ and $\theta=-e_{1}$, the sign reversal of the reward instance of \citet{lattimore2017}. For $0<\epsilon\le1/4$, the third arm has gap $\epsilon$ and atomic distance $3\epsilon$ from $e_{1}$. The other normalized gap is $1/2$, so $\rho=1/3$ even as $d/\Delta_{\min}=2/\epsilon$ diverges. The raw gap disappears as two arms merge, while comparing them stays equally hard. The stationary benchmark in \eqref{eq:9} is
$\mathcal{G}^*=8$, and the margin bound $2d\Delta_{\max}/\rho^{2}$ equals $36$ (Appendix~\ref{sec:A.2}).    
\end{example}
\section{Learning a Protected Vertex}\label{sec:3}

\begin{definition}[Protected cone]\label{res:4}
A vertex $v$ is protected at margin $m\in(0,1]$ if, almost surely,
\begin{equation}\label{eq:6}
  \langle a-v,\ell_t\rangle\ge m\|a-v\|_{\A,*}\qquad(a\in\A\setminus\{v\},1\le t\le T).
\end{equation}
\end{definition}
Within this cone, the losses depend arbitrarily on the past. By Lemma~\ref{res:3}, $\|\ell_{t}-\theta\|_{\A}\le\rho-m$ implies
\eqref{eq:6} at $v=x^*$, and larger corruption directed into the cone is also allowed. Every round has minimizer
$v$, meaning that regret against $v$ equals $R_{T}$.

\para{A sequential test for the best vertex.} The cone is convex, so the average loss over any set of
rounds also has margin $m$ at $v$ (drift does not bias the ranking). Algorithm~\ref{alg:1} averages G-optimal
estimates and samples while the empirical margin $\hat\rho$ of the empirical minimizer $\hat v$ is within the confidence radius $\rad(n,t)=\sqrt{2d\iota_t/n}+4d\iota_t/(3n),\ \iota_t=\log(4K^2t^4),$ for $n$ samples. The learner runs with $m$ unknown. The analysis shows that $\bar n(m)=\lceil13d\iota_{T}/m^{2}\rceil$
samples are sufficient.

\begin{definition}[Exposure of the certificate]\label{res:5}
Fix $v,m$ and the deficits $\delta_{t}$ from \eqref{eq:3}. Let $s_{j}$ be the
round of the $j$th design draw of Algorithm~\ref{alg:1}, $n_{t}$ the number of design draws before round $t$, and
$D_{n}=\sum_{j\le n}\delta_{s_j}$. The exposure counts the rounds in which the sample average has lost more than
half of its signal, i.e., 
\[
  U_T=\sum_{t\le T}\mathbf1\{n_t>0,D_{n_t}>mn_t/2\}.
\]
\end{definition}

\begin{algorithm2e}[tb]
\small
\caption{Certified greedy play}\label{alg:1}
\KwIn{Arm distances $g_{av}$ and $\pi_G$.}
Set $n=0$, $Z=0$, $\hat\rho=0$ and take $\rad(0,t)=+\infty$\;
\For{$t=1,\ldots,T$}{
  \If{$n>0$}{
    Set $\hat\theta=Z/n$ and choose $\hat v\in\arg\min_{a\in\A}\langle a,\hat\theta\rangle$ with fixed tie breaking\;
    Compute $\hat\rho=\min_{a\ne\hat v}\langle a-\hat v,\hat\theta\rangle/g_{a\hat v}$\;
  }
  \eIf{$\hat\rho\le\rad(n,t)$}{
    Draw $x_t\sim\pi_G$, observe $y_t$, then set $Z\leftarrow Z+V_G^{-1}x_ty_t$, $n\leftarrow n+1$\;
  }{Play $x_t=\hat v$\;}
}
\end{algorithm2e}

\begin{proposition}[Margin adaptation and excursion exposure]\label{res:6}
Under \eqref{eq:6} with any unknown $m\in (0,1]$, Algorithm~\ref{alg:1} satisfies
\[
  R_{T}\le2\min\{T,\bar n(m)\}+2.
\]
For arbitrary predictable bounded losses and any $(v,m)$ as in Definition~\ref{res:5}, it satisfies
\[
  R_T\le2\min\{T,\bar n(m/2)\}+4\E[U_T]+2\E\left[\sum_{t\le T}(\delta_t-m)_+\right]+2.
\]
Both bounds hold at vertices of arbitrary degree.
\end{proposition}

\begin{proofsketch}
With high probability the radius is valid for all arm pairs and sample sizes at once.
A passed test then selects $v$, after which greedy play has zero regret, and $\bar n(m)$ samples suffice to
pass. Under excursions, the extra terms count rounds with a corrupted average and rounds in which
another arm beats $v$ (Appendix~\ref{sec:B}).    
\end{proofsketch}

At $v=x^*$ and $m=\rho/2\le1$, these terms satisfy $\delta_{t}\le(\|\ell_{t}-\theta\|_{\A}-\rho/2)_{+}$ and $(\delta_{t}-m)_{+}\le (\|\ell_{t}-\theta\|_{\A}-\rho)_{+}$. Exposure vanishes if $D_{n}\le mn/2$ for every $n$, and otherwise it can outlast the
excursions.

\begin{lemma}[Cost of learning a protected vertex]\label{res:7}
For every $d\ge2$ and $0<m\le1/32$, there is a
common action set with $K=2d-1$ arms and a family of stationary binary-feedback laws indexed
by $j=0,\ldots,d-1$, each with normalized cone margin exactly $m$, such that the regrets $R^{(j)}_{T}$ under
these laws satisfy, for every randomized policy and every horizon $T\ge1$,
\[
  \max_{0\le j\le d-1}R_T^{(j)}\ge\frac{d-1}{144m^2}\log\left(1+\frac{27Tm^4}{d-1}\right).
\]
The maximum includes the base law $j=0$. With one additional zero arm, the same lower bound
holds with a simple optimal vertex in every instance.
\end{lemma}

For $T\ge((d-1)/m^{4})^{2}$, Proposition~\ref{res:6} and Lemma~\ref{res:7} give the worst-case order $dm^{-2}\log T$ on this class with $K=2d-1$. In the hard family, changing one of $d-1$ coordinates changes the
optimizer. It shifts the mean of an informative arm with constant gap by $3m$, and that of a cheap arm
with gap $3m^{2}$ by $6m^{2}$. Either arm yields relative entropy at most $72m^{2}$ per unit of regret, so ruling
out all $d-1$ alternatives costs order $dm^{-2}\log T$ (Appendix~\ref{sec:B}).
\section{Recovery After Cone Excursions}\label{sec:4}
Algorithm~\ref{alg:1} averages all samples equally, so a corrupted observation is never forgotten and $U_{T}$ can
far exceed the length of an excursion. Thus, we seek a bound that charges each excursion on the rounds
when it occurs.

\begin{proposition}[Corrupting predictable exploration]\label{res:8}
Fix a scalar reference loss $\theta\in(0,1/2]$. Run
Algorithm~\ref{alg:1} on $\A=\{-1,1\}$ with the G-optimal design concentrated on $+1$. There are predictable
losses with $C_{T}=O(\theta^{-1}\log T)$ and $R_{T}=\Omega(\theta T)$ as $T\to\infty$. This rules out an $O(\log T+C_{T})$
guarantee for this algorithm.
\end{proposition}

The adversary predicts the design rounds and corrupts those samples. The remedy to this phenomenon, as we propose, is a \emph{private coin}: the learner randomizes when to probe, that is, to draw an arm for information, and the loss is fixed before the coin is revealed.

\begin{proposition}[Recovery from cumulative cone deficits]\label{res:9}
Fix a vertex $v$, $0<m\le1$, and write
$B=B_{T}(v,m)=\E[\sum_{t\le T}\delta_{t}]$. Let $\bar p_{v}=\max\{1,\log r_{v}\}$. Algorithm~\ref{alg:2}, given the action geometry
and $T$, satisfies for all such $(v,m)$, with a universal constant,
\[
  R_T=O\left(\frac{d+\min\{r_v,d\bar p_v\}}{m^2}\log(2KT)+\frac Bm\right).
\]
At a simple vertex, the bound is $O(dm^{-2}\log(2KT) + B/m)$. This covers every polygon. 
\end{proposition}

\para{Testing the incumbent along its edges.} We refer to a vertex $c$ as the \emph{incumbent} if it is the vertex minimizing the cumulative loss estimate from all draws of $\pi_{G}$, which we call \emph{global draws}. A vertex is optimal exactly when no incident edge decreases the loss, so the learner tests one hypothesis per edge. For the edge from
$c$ toward $a_{i}$ put $u_{i}=(a_{i}-c)/g_{ca_i}$, and keep a positive score $W_{cik}$ for each learning rate $\eta_{k}$. The scores at $c$ form its row. Each score is a betting statistic. If moving along $u_{i}$ never increases the loss, it is a nonnegative supermartingale. Thus, by Ville's inequality, a large score is evidence that this edge leads away from the optimum. A row is directed if $r_{c}<d\bar p_{c}$, with probes of one edge at a time, and pooled otherwise, with all edges updated by each global draw.

A directed draw for edge $i$ uses the minimum-mass representation $u_{i}=\sum_{a}\omega_{ia}a$, where
$\sum_{a}|\omega_{ia}|=1$. It plays arm $a$ with probability $|\omega_{ia}|$, and the signed feedback has mean $\langle u_{i},\ell_{t}\rangle$. With
$W_{i}$ being the weighted average of $W_{cik}$ over $k$, we set
\[
  H=\frac1{\max\{1,\sum_i1/W_i\}},\qquad q_i=H/W_i.
\]
Then, probe edge $i$ with probability $q_{i}/2$, make a global draw with probability $\sum_{i}q_{i}/2$, and otherwise play $c$. Edges with strong evidence are probed rarely, and $q_{i}W_{i}=H$ for every edge. A pooled row
makes a global draw with probability $\min\{1,1/z_{c}\}$, where $z_{c}$ aggregates its scores. After feedback
the learner samples a branch label, which names the component of the mixture $\pi_{t}$ that produced $x_{t}$.
Appendix~\ref{sec:C} gives the label law and the updates.

\begin{algorithm2e}[tb]
\small
\caption{Private edge comparisons}\label{alg:2}
\KwIn{Horizon $T$, geometry and $\pi_G$. Use the rates and initial scores in Appendix~\ref{sec:C.1}.}
Set the cumulative loss estimate $\hat\Theta=0$\;
\For{$t=1,\ldots,T$}{
  Choose a vertex $c$ minimizing $\langle c,\hat\Theta\rangle$\;
  \eIf{$r_c<d\bar p_c$}{
    Assign mass $q_i/2$ to edge $i$ with arm law $(|\omega_{ia}|)_a$, and $\sum_i q_i/2$ to $\pi_G$\;
  }{Assign mass $\min\{1,1/z_c\}$ to $\pi_G$ using the pooled score in \eqref{eq:10}\;}
  Assign the remaining mass to $c$, sample the arm $x_t$, observe $y_t$ and draw its branch label by \eqref{eq:12}\;
  On a global draw add $V_G^{-1}x_ty_t$ to $\hat\Theta$. If the current row is pooled, update all its edges by \eqref{eq:11}\;
  On a directed draw of edge $i$ multiply $W_{cik}$ by $1+\eta_k\operatorname{sign}(\omega_{ix_t})y_t$ for every $k$\;
}
\end{algorithm2e}

\para{Why incident edges are sufficient.} For any vertex $v\ne c$, the direction from $c$ to $v$ is a nonnegative
combination of the edge directions at $c$. In a directed row the same combination of scores, weighted
over learning rates, is nonnegative and has expected change proportional to $H\langle v-c,\ell_{t}\rangle$, which is
negative while $v$ beats $c$. The combination is nonnegative, so its total expected decrease is at most
its initial value plus its increase in rounds with a deficit, which bounds the rounds spent at a wrong
incumbent with $H=1$. When $H<1$, a global draw occurs with probability one half and corrects
the estimate.

\begin{proposition}[Randomization inside a protected cone]\label{res:10}
Fix $0<\epsilon\le0.1$, $0<\xi\le1$, and
$\A_{\epsilon}=\{e_{1},e_{2},(1-\epsilon,2\epsilon)\}$. For every deterministic policy, there are two predictable binary-feedback
environments, each satisfying Definition~\ref{res:4} with margin $\xi/3$, such that $\max\{R^{(1)}_{T},R^{(2)}_{T}\}\ge\xi T/2$. The optima are $e_{1}$ and $e_{2}$.
\end{proposition}

As a result, we can see that randomization, which is classically necessary against a predictable adversary \citep{lattimore2020}, is required even with a fixed protected vertex.
\section{The Sharp Cost of Excursions}\label{sec:5}
Proposition~\ref{res:9} charges a constant for every probe. Probing rounds also carry feedback to learn from,
so a bandit algorithm can choose most of their arms, and $N$ of them then cost order $\sqrt{N}$. A signed
comparison with each fixed vertex controls the incumbent's regret between probing rounds, and a
bound on score growth over every suffix of the data controls the random number $N$.

\begin{proposition}[Uniform recovery]\label{res:11}
Define $F=d\max\{2,\log(K/d)\},\ p_v=\max\{1,\log(r_v/d)\}$, and $C_v=d\log(2KT)+dp_v\log(2T).$
Given only the geometry and $T$, Algorithm~\ref{alg:3} satisfies, for every predictable law, every vertex $v$ and
every $m\in(0,1]$, with a universal constant,
\[
  R_T=O\left(\min\left\{\sqrt{FT},\frac{C_v}{m^2}+\sqrt{\frac{FB_T(v,m)}m}\right\}\right).
\]
The same run permits choosing $(v,m)$ to minimize the bound in analysis.
\end{proposition}

At $r_{v}=O(d)$, this keeps the protected rate and allows arbitrary excursions. The number of arms
enters the drift term through $F$, while the degree enters the zero-budget term through $p_{v}$.

\subsection{The private sampling rule}\label{sec:5.1}
We say that a round is active if the learner samples from a mixture of a bandit law, global draws and directed
draws, and inactive if it plays the incumbent $c$. Let $A_{t}$ indicate activation, write $\E^{\mathrm{act}}_{t}[\cdot]=\E[\cdot| \mathcal{F}_{t-1},A_{t}=1]$, and let $j$ be one plus the number of earlier active rounds. Given activation, a global
draw has probability $\beta_{j}=\min\{1,\sqrt{F/j}\}/4$ and adds $V^{-1}_{G}x_{t}y_{t}/\beta_{j}$ to the cumulative loss estimate,
an unbiased increment. The incumbent minimizes this estimate.

For each vertex $w\ne c$, define $(w-c)/g_{cw}=\sum_{i}\kappa^{cw}_{i}u_{i}$ with nonnegative coefficients of minimum
sum, and put $L_{c}=\max_{w\ne c}\sum_{i}\kappa^{cw}_{i}$. This constant sets the initial scores and their floor. Each row $c$ now has one positive score $W_{i}$ per edge. For $p=p_{c}$, set
\[
  z=\left(\frac1d\sum_iW_i^{-p}\right)^{-1/p},\quad\tau_i=\frac z{W_i},\quad\psi_i=\frac{\tau_i^p}d,\quad\Gamma=\sum_i\psi_i\tau_i.
\]
The aggregate $z$ is small when any edge has weak evidence, and $\psi_{i}$ gives such edges more weight.
Normalizing by $d$ yields $\sum_{i}\psi_{i}=1$, $\sum_{\tau_i>1}\tau_{i}\le d$ and $\Gamma\ge(d/r_{c})^{1/p}\ge e^{-1}$. Fix a constant
$\bar\eta\in[1/64,1/4]$ and, for this algorithm, define
\[
  \eta_j=\bar\eta\min\left\{\frac{\beta_j}{pd},\sqrt{\frac{\beta_j\log(2T)}{pdj}}\right\},\quad H=\eta_jz/\Gamma,\quad q=\frac1{1+H}.
\]
Activate with probability $q$, which falls as evidence accumulates on every edge. Given activation,
reserve mass $\beta_{j}$ for a global draw, mass $\beta_{j}\tau_{i}/d$ for a directed draw of each edge with $\tau_{i}>1$, and the remainder for Tsallis FTRL \citep{zimmert2021}. Edges with $\tau_{i}\le1$ share the global observation, and the weaker
ones receive their own. On observing edge $i$ with conditional probability $\bar q_{i}$, add $HX_{i}/\bar q_{i}$ to its score
before applying a small positive floor, where $X_{i}$ is the unbiased estimate of $\langle u_{i},\ell_{t}\rangle$ from that draw.
Appendix~\ref{sec:D} specifies the floor and the FTRL update.
\begin{algorithm2e}[tb]
\small
\caption{Active recovery with private comparisons}\label{alg:3}
\KwIn{Horizon $T$, geometry, $\pi_G$ and the choice of estimator in Appendix~\ref{sec:D.1}.}
Initialize the global estimate and cumulative active losses to zero, and set $j=1$\;
\For{$t=1,\ldots,T$}{
  Choose a vertex $c$ minimizing the global estimate and initialize its scores to $1/(TL_c)$ on first use\;
  Compute $\tau_i,H,q$ from the current row and form $P_j$ by \eqref{eq:14}\;
  Form $Q_j$ with mass $\beta_j$ on $\pi_G$, mass $\beta_j\tau_i/d$ on each directed law with $\tau_i>1$, and the remaining mass on $P_j$\;
  Draw $x_t$ from the mixture of $c$ with mass $1-q$ and $Q_j$ with mass $q$, observe $y_t$ and draw the label by \eqref{eq:12}\;
  \If{the label is active}{
    On a global draw add $V_G^{-1}x_ty_t/\beta_j$ to the global estimate\;
    Update observed edges by \eqref{eq:13} using the probabilities conditional on activation\;
    Add the chosen loss estimate based on $Q_j$ to the cumulative active losses and set $j\leftarrow j+1$\;
  }
}
\end{algorithm2e}

\subsection{Why the rule works}\label{sec:5.2}
\textbf{Inactive rounds cost a constant.} Fix a vertex $w$ and consider the potential
\begin{equation}
  \Phi_w=\sum_{c\ne w}g_{cw}\sum_i\kappa_i^{cw}W_{ci}
\end{equation}
over initialized rows. Before flooring, its conditional mean change equals $  qH\langle w-c,\ell_{t}\rangle=(1-q)\langle w-c,\ell_{t}\rangle,$ which is the negative of the expected inactive regret against $w$, for every loss vector. Inactive regret is therefore
matched by an expected decrease of $\Phi_{w}$. The potential is nonnegative and starts near zero, so this
regret totals at most four over the horizon against any fixed comparator.

\textbf{Active rounds cost a square root.} Write $N$ for the number of activations. The learner runs
Tsallis FTRL with exponent $\alpha=1-d/F$ on least-squares loss estimates weighted by the full active
mixture $Q$. For its own law $P$ and the leverage scores $l_{i}$ of the arms $a_{i}$ under $Q$, the inequalities
$Q\ge P/2$, $P_{i}l_{i}\le2$ and $\sum_{i}P_{i}l_{i}\le2d$ imply $\sum_iP_i^{2-\alpha}l_i\le2d^\alpha.$ This bounds the estimation variance, and the exponent balances it against the regularization penalty,
as in \citet{itoMinimax2024}. The probe mass costs at most $4\beta_{j}$ per activation, so expected active regret is
$O(F+\sqrt{F\E[N]})$. For $K\le2d$, a shifted arm-loss estimator gives the same order.

\para{How often must the learner probe?} Put $D=\sum_{t}\delta_{t}$ and $\beta_{0}=\beta_{1}$. By a uniform martingale
bound, the global estimate selects a wrong incumbent on at most $O(d\log(2KT)/(m^{2}\beta_{N})+D/m)$
active rounds with high probability. At the correct incumbent let $\zeta_{i}$ be the relative score increment
before flooring, zero when unobserved. Then
\begin{equation}\label{eq:7}
  \sum_i\psi_i\E_t^{\rm act}[\zeta_i]\ge\eta_j(m-\delta_t),\qquad\sum_i\psi_i\E_t^{\rm act}[\zeta_i^2]\le ed\eta_j^2/\beta_j.
\end{equation}
The scores have drift proportional to the signal $m-\delta_{t}$ and noise that the directed draws keep bounded
on the weakest edges. Thus, each activation multiplies the evidence $z$ for $v$ by a factor of about
$1+\eta_{j}(m-\delta_{t})$ or more, and activation becomes rare once $z$ is large. Applying \eqref{eq:7} to the last half of
the activations, where the learning rates agree up to a factor two, Appendix~\ref{sec:D.2} proves that, except
with probability at most $T^{-2}$,
\begin{equation}\label{eq:8}
  N=O\left(\frac{C_v}{m^2\beta_N}+\frac Dm\right).
\end{equation}
Since $1/\beta_{N}=O(1+\sqrt{N/F})$, this gives $  \E[N]=O\left(\frac{C_v}{m^2}+\frac{C_v^2}{Fm^4}+\frac{B_T}m\right).$ Substitution in the active bound proves the claim. The bound $\sqrt{FT}$ follows from $N\le T$, and from
$R_{T}\le2T$ when $T<F$.

\subsection{Matching Lower Bounds}\label{sec:5.3}

\begin{proposition}[Excursion lower bound for general action sets]\label{res:12}
Let $d\ge2$, $d+1\le K\le de^{d}$,
$0<m\le1/64$, $b\ge0$ and $n_{b}=\lfloor\min\{T,b/m\}\rfloor\ge1$. Some full-dimensional action set forces every
policy to incur $\Omega(\min\{n_{b},\sqrt{Fn_{b}}\})$ regret on a predictable binary-feedback law with $B_{T}(v,m)\le b$
for some vertex $v$. The degree of $v$ is unrestricted.
\end{proposition}

\para{Proof idea for Theorem~\ref{res:1} and Proposition~\ref{res:12}}. For $K=2d$, every degree is at most $2d-1$, so
$F=2d$, $p_{v}=1$ and $C_{v}\le6d\log(dT)$, so Proposition~\ref{res:11} gives the upper bound in \eqref{eq:4}. For the lower
bound, Lemma~\ref{res:7} gives the first term at every horizon. For the excursion cost, let $n=n_{b}\ge1$ and hide one best coordinate on a simplex. Its advantage
over the other basis arms is $\min\{1,\sqrt{d/n}\}/8$ for the first $n$ rounds, below what $n$ samples can
detect among $d$ alternatives, and $2m$ thereafter. This coordinate stays optimal, so the prefix spends at
most $mn$ in deficit. A change of measure from zero loss bounds the learner's average weight on it.
For larger $K$, blocks of separated directions replace coordinates and give the additional logarithm
(Appendices \ref{sec:D.3} and \ref{sec:E.3}).

\para{Worst-case regret for general cardinalities.} At $b=mT$, Propositions~\ref{res:11} and \ref{res:12} determine
the worst-case order $\min\{T,\sqrt{FT}\}$ over action sets with $d+1\le K\le de^{d}$ and predictable losses.
\citet{itoMinimax2024} improved the $O(\sqrt{dT\log K})$ upper bound of \citet{bubeck2012} to $O(\sqrt{FT})$, noted
matching lower bounds at $K=d$ and $K=2^{d}$, and left the other cardinalities open. Proposition~\ref{res:12}
supplies the lower bound at all of them.
\section{The Cost of Recovery under Stationary Losses}\label{sec:6}
Proposition~\ref{res:6} learns a permanently protected vertex without a degree penalty. A policy that also
recovers must keep testing whether the optimum has changed. This section bounds the cost of those
tests from below.

\begin{proposition}[Necessary cost of recovery]\label{res:13}
For integers $h\ge256$, $J\ge1$ and $0<m\le1/64$,
put $M=2h+\lfloor e^{h/2048}\rfloor$, $d=Jh+1$, $r=JM$ and $K=2r+1$. There exists an action set with a
stationary protected law whose optimal vertex has degree $r$. Suppose a family of policies satisfies $  R_{T}\le\bar R_{T}+c_{0}\sqrt{FB_{T}(v,m)/m}$ for every vertex and predictable binary-feedback law on this set, with $c_{0}$ fixed and $\bar R_{T}=O(\log T)$
for this geometry. On that stationary law, for all sufficiently large $T$ and with a universal constant,
\[
  R_T=\Omega\left(\frac d{m^2}\max\{1,\log(r/d)\}\log T\right).
\]
The same order holds under a linear allowance $c_{0}B_{T}/m$ at fixed $m,c_{0}$, with a constant depending
on them. In particular, a uniform $O(dm^{-2}\log(KT)+B_{T}/m)$ guarantee fails.
\end{proposition}

\para{A hidden change of optimum.} Take $J$ orthogonal blocks of $h$ coordinates, each with a code of
$M$ unit vectors with pairwise inner products at most $1/16$. Each codeword $u$ gives two arms around
a common vertex $v_{0}$: $v_0 = (1, 0), a_u = (1 - 8m^2, mu), a'_u = (0, u)$. Under $\theta^{0}=(-1/4,0)$, these arms cost $2m^{2}$ and $1/4$ more than $v_{0}$. The alternatives make a uniformly
random $a_{u}$ from one block optimal in a window $(s,5s]$. With $\mu$ the posterior mean of $u$ given the
data, choose $\ell_{t}=(-1/4,-8m(u-\mu))$. Until some posterior mass reaches $M^{-1/2}$, $\|\mu\|_{2}\le1/3$
and $a_{u}$ is protected. Centering at $\mu$ makes the posterior-averaged feedback follow the stationary law
at every arm, so the data are distributed as if nothing had changed.

\para{One test for the whole block.} Under the stationary law, one vector martingale bounds the
posterior log-masses of all $M$ codewords at once, and its second moment is of order $m^{2}$ times the
stationary regret spent on the block. Detection requires a squared norm of order $(\log M)^{2}$ and thus
costs order $(\log M)^{2}/m^{2}$ per block. Without it some alternative has regret at least $2m^{2}s$ and budget
at most $3ms$, which the recovery guarantee forbids once $s$ exceeds some $s_{0}=O(\log T)$. Each
window starting at $5^{j}s_{0}$ and ending by $T$ forces this cost again under the same stationary law. As
$\log M=\Theta(h)$ and there are order $\log T$ windows for fixed geometry, this matches the leading
coefficient in Proposition~\ref{res:11} on this family (Appendix~\ref{sec:E.1}).

\begin{theorem}[Price of worst-case robustness]\label{res:14}
For integers $h\ge1$, $1\le J\le2^{h}$ and $0<\Delta\le 1/16$, put $d=Jh+1$ and $K=J2^{h}+1$. There is a full-dimensional $K$-arm set with a stationary
binary-feedback law under which every suboptimal arm has gap $\Delta$ and $\mathcal{G}^*=2(d-1)/\Delta$ in \eqref{eq:9}.
Suppose a family of policies has regret at most $T^{1/2+o(1)}$ uniformly over predictable binary-feedback
laws on this set. On the stationary law, with a universal constant $c>0$, we obtain $  \liminf_{T\to\infty}\frac{R_T}{\mathcal G^*\log T}\ge c\log K.$
\end{theorem}

The $o(1)$ term may depend on the set. At $J=\lceil2^{h}/h^{2}\rceil$ we have $K/d^{2}\to1$, so the factor grows
even when $K$ is quadratic in $d$. The alternatives in the proof react only to past arms and feedback, as
in the model of \citet{zhaoTan2026}. A leading term $O(\mathcal{G}^*\log T)$ with a universal constant is thus
impossible there, and their $\mathcal{G}^*\log K\log T$ is optimal in the worst case.

\begin{proofsketch}
The arms are $v_0$ and all scaled sign vectors of each block. If a learner samples a block too little in a window $(s, 5s]$, a hidden change costs it $\Omega(\Delta s)$ under some alternative. The worst-case bound rules this out for every $s \ge T^{1/2 + o(1)}$, which leaves order $\log T$ disjoint windows. Each forces stationary regret of $\Omega(h^2/\Delta)$ per block, which is a factor $h$ above the block's share of $\mathcal G^*$ (Appendix \ref{sec:E.2}). 
\end{proofsketch}
\section{Discussion and Conclusion}\label{sec:7}
A learner having found the best arm must keep sampling other arms in case the best arm changes. We
determined the regret cost of this sampling against an adversary that sees the sampling law before choosing each
loss. Let $m$ be the margin by which a vertex $v$ should beat every other arm, relative to their distance, and
let $B$ be the total expected shortfall below this margin. For $K=2d$ arms, small $m$ and long horizons, the
minimax regret is of order $dm^{-2}\log T+\sqrt{d\min\{T,B/m\}}$. The two terms are the cost of identifying
$v$ and the cost of the rounds in which drift hides its advantage. We also devised Algorithm~\ref{alg:3}, which achieves this rate without knowing $v$, $m$ or $B$. It probes at random times, so the adversary cannot target the probes. A bandit algorithm chooses most of the probed arms, so $N$ probes cost order $\sqrt N$. The learner probes less often as evidence for the current leader accumulates.

Protection against drift costs regret even when the losses never change. On some action sets, every learner
with worst-case regret $T^{1/2+o(1)}$ pays a factor of order $\log K$ above the asymptotic lower bound for
stationary losses (Theorem~\ref{res:14}). This answers the question of \citet{zhaoTan2026} in the negative.
Similarly, recovery at the rate of Proposition~\ref{res:11} from every vertex forces a factor $\log(r/d)$ at
some vertices of degree $r$ (Proposition~\ref{res:13}). In both constructions, the adversary hides a new
optimum while keeping the averaged feedback stationary.

Three questions remain to be addressed. (a) \emph{Which vertices of high degree force the factor $\log(r/d)$?} (b) \emph{Do oblivious changes
force the same penalties as adaptive ones?} (c) \emph{What are the optimal rates for detecting a change and for regret against the changing optimum?}

\clearpage
\bibliography{references}
\clearpage
\appendix
\crefalias{section}{appendix}
\crefalias{subsection}{appendix}
\section{Margin, benchmark and variance}\label{sec:A}

\subsection{The margin}\label{sec:A.1}

\textit{Proof of Lemma~\ref{res:3}.} The vertex $x^*$ is not the unique minimizer of $\theta^{\prime}$ if and only if $\langle a-x^*,\theta^{\prime}-\theta\rangle\le -\Delta_{a}$ for some $a\ne x^*$. By norm duality the least $\|\theta^{\prime}-\theta\|_{\A}$ for a fixed $a$ is $\Delta_{a}/\| a-x^*\|_{\A,*}$, and it
is attained. Minimizing over $a$ proves \eqref{eq:5}. Duality also gives
\[
  \langle a-x^*,\ell_{t}\rangle\ge\Delta_{a}-\|\ell_{t}-\theta\|_{\A}\| a-x^*\|_{\A,*}\ge(\rho-\|\ell_{t}-\theta\|_{\A})\| a-x^*\|_{\A,*}.\square
\]

\subsection{Computation for the running example}\label{sec:A.2}
Let $\nu=(\nu_{a})_{a\in\A}$ be an allocation of samples with information matrix $V(\nu)=\sum_{a}\nu_{a}aa^{\top}$, and set
\begin{equation}\label{eq:9}
  \mathcal G^*=\inf_{\nu\ge0,V(\nu)\succ0}\left\{\sum_a\nu_a\Delta_a:\|a-x^*\|_{V(\nu)^{-1}}^2\le\Delta_a^2/2\quad\forall a\ne x^*\right\}.
\end{equation}
This is the least regret, per unit of $\log T$, of estimating every gap well enough to rule out the other
arms under unit-variance Gaussian feedback \citep{lattimore2017}. Samples of the
optimal arm are free, so the infimum allows limiting designs.

Write $a_{3}=(1-\epsilon,2\epsilon)$. The displacements $e_{2}-e_{1}$ and $a_{3}-e_{1}$ have gauges $2$ and $3\epsilon$. Signed
basis decompositions give the upper bounds and the dual vector $(-1,1)$ attains both. With gaps $1$ and
$\epsilon$ the normalized gaps are $1/2$ and $1/3$, so $\rho=1/3$. The design constraint for $a_{3}$ and matrix Cauchy--Schwarz imply $V_{22}(\nu)\ge(2\epsilon)^{2}/(\epsilon^{2}/2)=8$. The cost $\nu_{2}+\epsilon\nu_{3}$ dominates $V_{22}(\nu)=\nu_{2}+4\epsilon^{2}\nu_{3}$.
Allocations $(\nu_{1},\nu_{2},0)$ are feasible for every $\nu_{2}>8$ and sufficiently large $\nu_{1}$, so $\mathcal{G}^*=8$.

\subsection{The Gaussian benchmark}\label{sec:A.3}

\begin{proposition}[Margin bound for the Gaussian benchmark]\label{res:15}
If $\theta$ has a unique minimizer with
margin $\rho$, then $\mathcal{G}^*\le2d\Delta_{\max}/\rho^{2}$.
\end{proposition}

\textit{Proof.} Take $\nu=(2d/\rho^{2})\pi_{G}$, so $V(\nu)=(2d/\rho^{2})V_{G}$ and every arm $a^{\prime}$ has $\| a^{\prime}\|^{2}_{V(\nu)^{-1}}\le\rho^{2}/2$.
Decomposing $a-x^*$ into arms with total mass $\| a-x^*\|_{\A,*}$, the triangle inequality and \eqref{eq:5} give
$\| a-x^*\|^{2}_{V(\nu)^{-1}}\le\| a-x^*\|^{2}_{\A,*}\rho^{2}/2\le\Delta^{2}_{a}/2$. The cost is $(2d/\rho^{2})\sum_{a}\pi_{G}(a)\Delta_{a}\le2d\Delta_{\max}/\rho^{2}$. $\square$

\subsection{Variance in the atomic gauge}\label{sec:A.4}

\begin{lemma}[Gauge variance]\label{res:16}
Let $0<\beta\le1$ and suppose $\pi_{t}\ge\beta\pi_{G}$ coordinatewise. With
$V_{t}=\sum_{a}\pi_{t}(a)aa^{\top}$, the estimate $\hat\ell_{t}=V^{-1}_{t}x_{t}y_{t}$ satisfies $\E_{t}[\hat\ell_{t}]=\ell_{t}$ under \eqref{eq:1}. For every predictable
direction $u$,
\[
  |\langle u,\hat\ell_{t}\rangle|\le d\| u\|_{\A,*}/\beta,\E_{t}[\langle u,\hat\ell_{t}\rangle^{2}]\le d\| u\|^{2}_{\A,*}/\beta.
\]
\end{lemma}

\textit{Proof.} The identity $\E_{t}[x_{t}y_{t}]=V_{t}\ell_{t}$ gives unbiasedness. Since $V_{t}\succeq\beta V_{G}$, every arm $a$ has
$\| a\|^{2}_{V_t^{-1}}\le d/\beta$. Decomposing $u$ into arms of total mass $\| u\|_{\A,*}$ gives $\| u\|_{V_t^{-1}}\le\| u\|_{\A,*}\sqrt{d/\beta}$.
Then $|\langle u,\hat\ell_{t}\rangle|\le\| u\|_{V_t^{-1}}\| x_{t}\|_{V_t^{-1}}|y_{t}|$ and $\E_{t}[\langle u,\hat\ell_{t}\rangle^{2}]\le u^{\top}V^{-1}_{t}\E_{t}[x_{t}x^{\top}_{t}]V^{-1}_{t}u=\| u\|^{2}_{V_t^{-1}}$. $\square$
\section{Margin adaptation and cone-excursion proofs}\label{sec:B}

\textit{Proof of Proposition~\ref{res:6}.} For each unordered arm pair choose $u=(a-a^{\prime})/g_{aa'}$, and let $X_{j}= \langle u,V^{-1}_{G}x_{s_j}y_{s_j}\rangle$ and $\mu_{j}=\langle u,\ell_{s_j}\rangle$ at the $j$th design draw. Given the history $\mathcal{H}_{j}$ before this draw,
Lemma~\ref{res:16} with $\beta=1$ yields
\[
  \E[X_{j}|\mathcal{H}_{j}]=\mu_{j},|X_{j}|\le d,\E[X^{2}_{j}|\mathcal{H}_{j}]\le d,|\mu_{j}|\le1.
\]
Thus $X_{j}-\mu_{j}$ has conditional mean zero, variance at most $d$ and absolute value at most $2d$. The
martingale Bernstein inequality bounds each one-sided tail of the sum at $x>0$ by $\exp[-x^{2}/(2nd+ 4dx/3)]$, so for every $\iota>0$
\[
  \Pr\left[\left|\sum_{j\le n}(X_j-\mu_j)\right|>\sqrt{2nd\iota}+4d\iota/3\right]\le2e^{-\iota}.
\]
Sample times are adaptive, so we continue G-optimal draws with bounded predictable losses after
round $T$ and apply this at every fixed $n$.

Let $\mathcal{E}_{t}$ be the event that the bound holds with $\iota=\iota_{t}$ for every arm pair and every $1\le n\le n_{t}$. A
union bound over pairs and fixed $n\le t$ yields
\[
  \Pr[\mathcal E_t^c]\le K(K-1)te^{-\iota_t}\le1/(4t^3),
\]
so $\Xi_{T}=\sum_{t\le T}\mathbf{1}\{\mathcal{E}^{c}_{t}\}$ has mean below $1/3$. Let $\bar\ell_{n}=n^{-1}\sum_{j\le n}\ell_{s_j}$. If $\bar\ell_{n}$ has positive normalized
gaps at $v$, a passed test on $\mathcal{E}_{t}$ selects $v$. Otherwise the empirical and true normalized gaps between $v$
and $\hat v$ would have opposite signs and differ by more than $\operatorname{rad}(n,t)$.

Under protection, these average gaps are at least $m$. If $n\ge\bar n(m)$ and $t\le T$, then
\[
  \rad(n,t)\le m\left(\sqrt{2/13}+4m/39\right)<m/2.
\]
On $\mathcal{E}_{t}$ the empirical minimizer is then $v$ with margin above $\operatorname{rad}(n,t)$, and the test passes. Hence the
total number of design draws satisfies $n_{T+1}\le\min\{T,\bar n(m)\}+\Xi_{T}$. Greedy rounds on $\mathcal{E}_{t}$ have zero
regret, and every other round costs at most two, so
\[
  R_{T}\le2\min\{T,\bar n(m)\}+4\E[\Xi_{T}]<2\min\{T,\bar n(m)\}+2.
\]

Under excursions, the average normalized gap at $v$ is at least $m-D_{n}/n$, which is at least $m/2$
outside the rounds counted by $U_{T}$. When also $n\ge\bar n(m/2)$,
\[
  \rad(n,t)\le(m/2)\left(\sqrt{2/13}+2m/39\right)<m/4,
\]
so the test passes and selects $v$ on $\mathcal{E}_{t}$. Therefore $n_{T+1}\le\min\{T,\bar n(m/2)\}+U_{T}+\Xi_{T}$, and the
expected regret against $v$ is at most $2\E[n_{T+1}]+2\E[U_{T}]+2\E[\Xi_{T}]$. For any arm $a$,
\[
  \langle v-a,\ell_{t}\rangle\le g_{av}(\delta_{t}-m)\le2(\delta_{t}-m)_{+}(a\ne v).
\]
Taking expectations and then the maximum over fixed arms proves the excursion bound. $\square$

\textit{Proof of Proposition~\ref{res:8}.} Here $V_{G}=1$. Use exact feedback $y_{t}=x_{t}\ell_{t}$. The design rounds are
predictable, so the environment sets $\ell_{t}=-\theta$ on them and $\ell_{t}=\theta$ otherwise. Every design observation
equals $-\theta$, so the empirical minimizer is always the wrong vertex $+1$, with empirical margin $\theta$. The
preceding bound on $\operatorname{rad}$ gives $n_{T+1}\le\bar n(\theta)$ on every path, and $C_{T}=2\theta n_{T+1}=O(\theta^{-1}\log T)$.
Against arm $-1$, each design round has regret $-2\theta$ and each greedy round has regret $2\theta$. Therefore
\[
  R_{T}\ge2\theta(T-2n_{T+1}),
\]
which is linear in $T$ for fixed $\theta$. $\square$

\textit{Proof of Proposition~\ref{res:10}.} Number the arms $1,2,3$ in the order listed. Given the history, the index
$j$ of the deterministic policy's next arm is predictable. Define the first environment's loss by
\[
  \ell_t^{(1)}=\begin{cases}(0,\xi),&j=1,\\(-\xi,0),&j=2,\\(-2\epsilon\xi/(1-\epsilon),\xi),&j=3,\end{cases}\qquad\ell_t^{(2)}=-\ell_t^{(1)}.
\]
Both selected-arm means are zero, so the two environments can be coupled to give identical feedback
and actions. The pair gauges are $g_{12}=2$, $g_{13}=3\epsilon$, and $g_{23}=2-3\epsilon$: signed basis decompositions
give the upper bounds and dual vectors $\pm(1,-1)$ attain them. Direct substitution gives normalized
gaps at least $\xi/3$ at $e_{1}$ in environment 1 and at least $(1-2\epsilon)\xi/2\ge0.4\xi$ at $e_{2}$ in environment 2. Both
loss norms are at most $\xi$. The sum of the two regrets in each coupled round is $\xi,\xi$, or $\xi(1+\epsilon)/(1-\epsilon)$,
respectively. Summation and expectation give $R^{(1)}_{T}+R^{(2)}_{T}\ge\xi T$, proving the result. $\square$

\textit{Proof of Lemma~\ref{res:7}.} Use the coordinate basis $e_{0},\ldots,e_{d-1}$. The action set consists of these basis
vectors and $a_{i}=(1-m)e_{0}+2me_{i}$ for $1\le i\le d-1$. Its convex hull is full-dimensional since the
basis vectors lie on the coordinate-sum-one hyperplane and each $a_{i}$ has coordinate sum $1+m$. In
law $0$, the loss $\theta$ has coordinates $\theta_{0}=-1/3$ and $\theta_{i}=-1/6+3m/2$ for $i\ge1$. Law $j\ge1$ changes
just $\theta_{j}$ to $-1/6-3m/2$. Feedback is binary with mean $\langle x_{t},\theta\rangle$, independent across rounds given the
arms. All means belong to $[-1/2,1/2]$.

In law $0$, arm $e_{0}$ is optimal and $a_{i}$ has gap $3m^{2}$. In law $j$, arm $a_{j}$ is optimal, $e_{0}$ has gap $3m^{2}$,
and every other $a_{i}$ has gap $6m^{2}$. The gauge of $a_{i}-e_{0}$ equals $3m$: the signed basis representation
attains this upper bound, and the dual vector $(-1,1,\ldots,1)$ has action norm one and attains the same
value. Also $\| a_{i}-a_{j}\|_{\A,*}\le4m$. Each probing arm $e_{i}$, $i\ge1$, has gap at least $1/6-3m/2\ge2m$
in every law and lies at gauge distance at most two from the optimizer. These inequalities certify
margin exactly $m$ in every law.

Let $\mathbb{P}_{j}$ be the law of the history and $R_{j}$ its expected regret. Under law $0$, let $R_{0,i}$ be the expected
regret from pulls of $e_{i}$ and $a_{i}$. These sum to $R_{0}$, so choose $j$ with $R_{0,j}\le R_{0}/(d-1)$. Laws $0$ and $j$
differ in mean only on these two arms, by $3m$ on $e_{j}$ and $6m^{2}$ on $a_{j}$. For binary laws with means
$\mu,\mu^{\prime}\in[-1/2,1/2]$, relative entropy is at most $(\mu-\mu^{\prime})^{2}/(1-\mu^{\prime2})\le4(\mu-\mu^{\prime})^{2}/3$. The divergences
are thus at most $12m^{2}$ and $48m^{4}$ per pull, at gaps under law $0$ of at least $1/6$ and exactly $3m^{2}$. The
bandit divergence decomposition \citep{lattimore2020} gives $\operatorname{KL}(\mathbb{P}_{0}\|\mathbb{P}_{j})\le72m^{2}R_{0,j}$
for any adaptive randomized policy.

Let $\mathcal{E}$ be the event that $e_{0}$ is played at most $T/2$ times. Regret under law $0$ on $\mathcal{E}$, and under law
$j$ on $\mathcal{E}^{c}$, is at least $3m^{2}T/2$ in cumulative mean loss. With $R=\max_{i}R_{i}$, the Bretagnolle--Huber
inequality \citep{bretagnolle1979} gives
\[
  R\ge\frac{3m^2T}8\exp(-72m^2R/(d-1)).
\]
Set $x=72m^{2}R/(d-1)$, so $xe^{x}\ge27Tm^{4}/(d-1)$. Since $2\sinh x\ge x$ for $x\ge0$, we have
$e^{2x}\ge1+xe^{x}$. Taking logarithms yields the bound. At $T\ge((d-1)/m^{4})^{2}$, the logarithm in the
lower bound is at least $(\log T)/2$ and $\log(KT)=O(\log T)$.

The bound also holds with simple optimal vertices on $K=2d$ arms. Adjoin the zero arm.
Its binary mean is zero in every law, its gap is at least $1/3$, and adding zero preserves the atomic
gauge. Now $\sum_{i}R_{0,i}\le R_{0}$, which suffices for the same test. At $e_{0}$ the tangent cone is generated
by the $d$ independent rays $-e_{0},a_{j}-e_{0}$ because $e_{j}-e_{0}=-e_{0}/2+(a_{j}-e_{0})/(2m)$. At $a_{i}$ the $d$
directions $e_{0}-a_{i}$, $e_{i}-a_{i}$ and $a_{j}-a_{i}$, $j\ne i$, form a basis, and they generate the remaining rays
since $e_{j}-a_{i}=(e_{i}-a_{i})+(a_{j}-a_{i})/(2m)$ and $-a_{i}=((1-m)/m)(e_{0}-a_{i})+2(e_{i}-a_{i})$. Thus
each possible optimum is simple. $\square$
\section{Recovery algorithms and proofs}\label{sec:C}

\subsection{Geometry and implementation}\label{sec:C.1}
At incumbent $c$, let $u_{cw}=(w-c)/g_{cw}$ for any other vertex $w$. Every direction from $c$ into
$\operatorname{conv}(\A)$ lies in the cone generated by the incident edges, so there is a nonnegative representation
$u_{cw}=\sum_{i}\kappa^{cw}_{i}u_{i}$ of minimum total mass. Let $L_{c}=\max_{w\ne c}\sum_{i}\kappa^{cw}_{i}$, which is at least one by norm
subadditivity. This and the atomic representation of $u_{i}$ are finite linear programs. Fix $(v,m)$ and $B$
as in Proposition~\ref{res:9}. If $L_{v}>2/m$, every admissible loss has $\delta_{t}\ge m/2$, since a smaller deficit would
give $\langle u_{vw},\ell_{t}\rangle>(m/2)L_{v}>1$ for a maximizing $w$. Then $R_{T}\le2T\le4B/m$. If $m<T^{-1/2}$, the
zero-budget term already covers $2T$. Hence assume $L_{v}\le2/m$ and $m\ge T^{-1/2}$.

Use rates indexed by $0\le k\le\bar k$, with weights $\varphi_{k}=4^{-k}/\sum^{\bar k}_{l=0}4^{-l}$. Initialize every score
$W_{cik}=1/(KL_{c})$. In a directed row use $\bar k=\lceil\log_{2}\sqrt{T}\rceil$, $\eta_{k}=2^{-k}/2$ and $W_{i}=\sum_{k}\varphi_{k}W_{cik}$. On
a directed draw of edge $i$ with observed arm $a$, set $X_{i}=\operatorname{sign}(\omega_{ia})y_{t}$ and multiply its scores by
$1+\eta_{k}X_{i}$.

In a pooled row take $p=\bar p_{c}$, $\bar k=\lceil\log_{2}(32p\sqrt{T})\rceil$ and $\eta_{k}=2^{-k}/(2d)$. Define
\begin{equation}\label{eq:10}
  z_{ck}=\left(\sum_i W_{cik}^{-p}\right)^{-1/p},\qquad z_c=\sum_k\varphi_k z_{ck}.
\end{equation}
Make a global draw with probability $q=\min\{1,1/z_{c}\}$ and play $c$ otherwise. For every edge in the
current pooled row, a global draw of arm $a$ sets
\begin{equation}\label{eq:11}
  W_{cik}\leftarrow W_{cik}+\eta_kz_{ck}X_i,\qquad X_i=\langle u_i,V_G^{-1}ay_t\rangle.
\end{equation}
Other rows are unchanged. Positivity follows from $z_{ck}\le W_{cik}$ and $\eta_{k}|X_{i}|\le1/2$ in either update.

For branch masses $\lambda_{l}$ and arm laws $\pi_{l}$, draw the arm from the mixture $\pi_{t}(a)=\sum_{l}\lambda_{l}\pi_{l}(a)$.
After feedback, draw the branch label with fresh randomness from
\begin{equation}\label{eq:12}
  \Pr[\text{label}=l\mid\mathcal F_{t-1},x_t=a,y_t]=\frac{\lambda_l\pi_l(a)}{\pi_t(a)}\qquad(\pi_t(a)>0).
\end{equation}
By Bayes' rule, label, arm and feedback have the same joint law as if the label were drawn first and
the arm from its branch. In particular, \eqref{eq:1} holds within each branch of positive mass.

\subsection{Counting wrong incumbents}\label{sec:C.2}

\textit{Proof of Proposition~\ref{res:9}.} We count rounds with $c\ne v$, then probes with $c=v$. Playing $v$ has zero
regret against $v$.

Apply the concentration bound of Appendix~\ref{sec:B} to the global draws, uniformly over arm pairs
and sample sizes, with $\iota=\log(4K^{2}T^{3})$. Outside an event of probability at most $T^{-2}$, every global
draw at a wrong incumbent has a distinct previous count $n\le128d\iota/m^{2}+2\sum_{t}\delta_{t}/m$, since a larger
count puts every average normalized gap at $v$ above $m/2$ with estimation error below $m/2$. Thus the
expected number of these draws is $O(d\iota/m^{2}+B/m)$.

Consider the nonnegative potential $\sum_{c\ne v,i,k}\kappa^{cv}_{i}\varphi_{k}W_{cik}/\eta_{k}$. Its initial value is at most $4d$, since
$W_{cik}=1/(KL_{c})$ initially and $\sum_{k}\varphi_{k}/\eta_{k}$ is at most $4$ in a directed row and $4d$ in a pooled row. At a
wrong incumbent let $\bar H_{t}=H/2$ in a directed row and $\bar H_{t}=qz_{c}$ in a pooled row. The conditional
expected change is $\bar H_{t}\langle u_{cv},\ell_{t}\rangle\le\bar H_{t}(\delta_{t}-m)$, and it is zero at $c=v$. Since $\bar H_{t}\le1$, telescoping
gives $m\E[\sum_{t:c\ne v}\bar H_{t}]\le4d+B$. A wrong directed round with $H=1$ has $\bar H_{t}=1/2$, and a wrong
pooled round with $z_{c}\ge1$ has $\bar H_{t}=1$. All other wrong rounds make a global draw with probability
at least $1/2$. Together with the global count this proves $O(d\iota/m^{2}+B/m)$ expected wrong rounds.

\subsection{Counting probes at the correct vertex}\label{sec:C.3}
In a directed row, take $k=\lceil\log_{2}(1/m)\rceil$, so $m/4\le\eta_{k}\le m/2$ and $\varphi_{k}\ge3m^{2}/16$. Conditional
on sampling an edge, its log score increases in expectation by at least $\eta_{k}(m/2-\delta_{t})$, by $\log(1+ x)\ge x-x^{2}$ for $|x|\le1/2$ and $|X_{i}|\le1$. Its expected score increase per round is at most
$\eta_{k}/(2\varphi_{k})$ because $q_{i}W_{i}\le1$. Jensen bounds each expected cumulative log growth by $\log(1+ KL_{v}T\eta_{k}/(2\varphi_{k}))=O(\log(2KT))$. Sum over $r_{v}$ edges. Only the sampled edge charges the deficit,
giving $O(r_{v}m^{-2}\log(2KT)+B/m)$ expected directed draws. The correct global draws have the
same expected count.

In a pooled row fix a scale, put $z=z_{vk}$, $W_{i}=W_{vik}$, $\psi_{i}=(z/W_{i})^{p}$, $\zeta_{i}=\eta_{k}zX_{i}/W_{i}$
and note $\sum_{i}\psi_{i}=1$. At $k=\lceil\log_{2}(32p/m)\rceil$ we have $m/(128pd)\le\eta_{k}\le m/(64pd)$ and
$\varphi_{k}\ge3m^{2}/[16(32p)^{2}]$. Here $|\zeta_{i}|\le1/(64p)$, so Taylor's formula gives $(1+\zeta_{i})^{-p}\le1-p\zeta_{i}+3p^{2}\zeta^{2}_{i}$.
Taking the negative logarithm of the $\psi_{i}$-weighted sum and using $-\log x\ge1-x$ shows that a global
draw changes $z$ to $z^{\prime}$ with
\[
  \log(z'/z)\ge\sum_i\psi_i\zeta_i-3p\sum_i\psi_i\zeta_i^2.
\]
Here $\sum_{i}\psi_{i}z/W_{i}=\sum_{i}\psi^{1+1/p}_{i}\ge r^{-1/p}_{v}\ge e^{-1}$ and this sum is at most one. By the projected
second moment bound, the conditional expected log growth is at least $\eta_{k}(m/e-\delta_{t})-3p\eta^{2}_{k}d\ge \eta_{k}(m/4-\delta_{t})$. Each $W_{i}$ has conditional expected increase at most $q\eta_{k}z\le\eta_{k}/\varphi_{k}$. Since $z\le W_{i}$
and $z\ge1/(eKL_{v})$ initially, Jensen bounds expected log growth by $\log[e(1+KL_{v}T\eta_{k}/\varphi_{k})]= O(\log(2KT))$. Summation gives $O(d\bar p_{v}m^{-2}\log(2KT)+B/m)$ correct draws. Each wrong round
or probe costs at most two against $v$. The fixed-comparator correction is at most $2B$. Selecting the
mode by $r_{c}<d\bar p_{c}$ yields Proposition~\ref{res:9}. $\square$
\section{Active recovery and the minimax law}\label{sec:D}

\subsection{Implementation of active recovery}\label{sec:D.1}
We complete the description in Section~\ref{sec:5}.1. Both loss estimates start at zero, and $u_{i}$, $\omega_{ia}$, $\kappa^{cw}_{i}$ and $L_{c}$
are as in Appendix~\ref{sec:C}.

\textbf{Incumbent.} Minimize the global loss estimate over arms, breaking ties at a vertex $c$. On the first
visit to $c$, set $W_{ci}=1/(TL_{c})$ for each incident edge, and write $W_{i}=W_{ci}$ and $p=p_{c}$. We have
$\sum_{i}\psi_{i}=1$, and by convexity of the power $1+1/p$, $\Gamma=d^{1/p}\sum_{i}\psi^{1+1/p}_{i}\ge(d/r_{c})^{1/p}\ge e^{-1}$.

\textbf{Sampling law.} Play $c$ with probability $1-q$. Otherwise draw from $Q_{j}$, which puts mass $\beta_{j}$ on
$\pi_{G}$, mass $\beta_{j}\tau_{i}/d$ on the directed law $(|\omega_{ia}|)_{a}$ of each edge with $\tau_{i}>1$, and the rest on the active
learner's law $P_{j}$ below. The directed masses sum to at most $\beta_{j}$, since $\sum_{\tau_i>1}\tau_{i}\le\sum_{i}\tau^{p}_{i}=d$. Thus
$Q_{j}\ge P_{j}/2$. The branch label is drawn after feedback by \eqref{eq:12}, so activation and probe type are
hidden when the loss is chosen.

\textbf{Update on activation.} A global draw of arm $a$ adds $V^{-1}_{G}ay_{t}/\beta_{j}$ to the global loss estimate and
updates all edges with $\tau_{i}\le1$, using $\bar q_{i}=\beta_{j}$ and $X_{i}=\langle u_{i},V^{-1}_{G}ay_{t}\rangle$. A directed draw updates its
selected edge, using $\bar q_{i}=\beta_{j}\tau_{i}/d$ and $X_{i}=\operatorname{sign}(\omega_{ia})y_{t}$. From the pre-draw values set
\begin{equation}\label{eq:13}
  W'_{ci}=\max\left\{\frac1{T^2L_c},W_{ci}+\frac{HX_i}{\bar q_i}\right\}.
\end{equation}
All other scores are unchanged. Every activation, probes included, feeds the active learner and
advances $j$. Inactive rounds make no updates.

\textbf{Active learner.} Index arms by $a_{i}$, write $I_{j}$ for the index sampled on activation $j$, and let $\mathcal{P}_{K}$ be
the set of probability vectors on the $K$ arms. Set $\alpha=1-d/F$ and $\gamma_{j}=\beta_{j}/(16d^{\alpha})$. Use Tsallis
regularization \citep{zimmert2021,itoMinimax2024} with
\begin{equation}\label{eq:14}
  \begin{aligned}P_j&=\arg\min_{P\in\mathcal P_K}\left\{\sum_{k<j}\langle P,\hat L_k\rangle+\Psi_\alpha(P)/\gamma_j\right\},\\\Psi_\alpha(P)&=\frac{K^{1-\alpha}-\sum_iP_i^\alpha}{\alpha(1-\alpha)}.\end{aligned}
\end{equation}
The loss estimate is least squares under the full active law,
\[
  V_j=\sum_i Q_j(i)a_i a_i^\top,\qquad\hat L_j(i)=a_i^\top V_j^{-1}a_{I_j}y_t.
\]
For $K\le2d$ an alternative uses the same $F$, $\beta_{j}$ and sampling rule with $\alpha=1/2$, $\gamma_{j}=4/\sqrt{j}$ and
$\hat L_{j}(i)=(1+y_{t})\mathbf{1}\{i=I_{j}\}/(2Q_{j}(i))$. Thus its penalty is $\sqrt{j}(\sqrt{K}-\sum_{i}\sqrt{P_{i}})$.

\subsection{Uniform recovery bound}\label{sec:D.2}

\textit{Proof of Proposition~\ref{res:11}.} \textbf{Inactive regret.} For a fixed vertex $w$, sum over initialized rows to form the
nonnegative potential
\[
  \Phi_w=\sum_{c\ne w}g_{cw}\sum_i\kappa_i^{cw}W_{ci}.
\]
Each initialization adds at most $2/T$ because $g_{cw}\le2$ and $\sum_{i}\kappa^{cw}_{i}\le L_{c}$. Given activation and the
history, each raw score increment has mean $H\langle u_{i},\ell_{t}\rangle$, since its observation probability cancels $1/\bar q_{i}$.
Averaged over activation, the conditional expected change from raw updates is
\[
  qH\langle w-c,\ell_{t}\rangle=(1-q)\langle w-c,\ell_{t}\rangle.
\]
Both sides vanish at $c=w$. Write $\zeta_{i}=HX_{i}/(\bar q_{i}W_{i})$ for the relative raw increment, zero off its
observation branch. Lemma~\ref{res:16} gives $|X_{i}|\le d$ on global draws, while directed observations satisfy
$|X_{i}|\le1$. In both cases $|\zeta_{i}|\le d\eta_{j}/(\beta_{j}\Gamma)\le e\bar\eta/p\le e/(4p)<1$. Raw scores therefore stay positive.
The floor adds at most $2/T^{2}$ to the potential each round, as for initialization.

Write $c(t)$ for the incumbent and $\Phi_{w,T}$ for the terminal potential. The potential starts at zero and
there are at most $T$ initializations, so telescoping gives
\[
  \E\left[\sum_{t=1}^T(1-A_t)\langle c(t)-w,\ell_t\rangle\right]\le2+\frac2T-\E[\Phi_{w,T}]\le4.
\]

\textbf{Active regret.} Let $N=\sum^{T}_{t=1}A_{t}$. The bounds below telescope pathwise at the realized $N$. With
$q_{t}$ the activation probability, any integrable contribution $G_{t}$ of an active round satisfies
\[
  \E\left[\sum_{t=1}^T A_tG_t\right]=\E\left[\sum_{t=1}^T q_t\E_t^{\rm act}[G_t]\right].
\]
Moments given the history and current activation therefore suffice, even as future activations depend
on current observations.

For the linear estimator write $P=P_{j}$ and $l_{i}=a^{\top}_{i}V^{-1}_{j}a_{i}$. Since $Q_{j}\ge P/2$ and $Q_{j}\ge\beta_{j}\pi_{G}$, the
rank-one bound $V_{j}\succeq P_{i}a_{i}a^{\top}_{i}/2$, the trace identity and G-optimality respectively imply
\[
  P_i l_i\le2,\quad\sum_i P_i l_i\le2d,\quad l_i\le d/\beta_j.
\]
The estimator has mean $\langle a_{i},\ell_{t}\rangle$ and second moment at most $l_{i}$. H\"older's inequality gives
\[
  \sum_iP_i^{2-\alpha}l_i\le\left(\sum_i(P_i l_i)^{1/\alpha}\right)^\alpha\le2d^\alpha.
\]
Cauchy--Schwarz gives $|\hat L_{j}(i)|\le\sqrt{l_{i}d/\beta_{j}}$. For $P_{i}\le\beta_{j}/d$ use $l_{i}\le d/\beta_{j}$, and otherwise use
$l_{i}\le2/P_{i}$ and $\alpha\ge1/2$. Either way $P^{1-\alpha}_{i}|\hat L_{j}(i)|\le2(d/\beta_{j})^{\alpha}$, so $\gamma_{j}P^{1-\alpha}_{i}|\hat L_{j}(i)|\le1/8$.

Let $\mathcal{J}_{j}$ denote the minimized objective and $f(x)=-x^{\alpha}/(\alpha(1-\alpha))$. Since $\Psi_{\alpha}\ge0$ and $\gamma_{j}$
decreases, first-order optimality at the interior point $P$ bounds $\langle P,\hat L_{j}\rangle-(\mathcal{J}_{j+1}-\mathcal{J}_{j})$ by the sum
over coordinates of $\{\}$
\[
  \sup_{x\ge0}(P_i-x)\hat L_j(i)-\mathcal D(x,P_i)/\gamma_j,
\]
where $\mathcal{D}(x,x^{\prime})=f(x)-f(x^{\prime})-f^{\prime}(x^{\prime})(x-x^{\prime})$. The maximizer is at most $2P_{i}$ because $f^{\prime\prime}(x)= x^{\alpha-2}$ gives $f^{\prime}(2P_{i})-f^{\prime}(P_{i})\ge P^{\alpha-1}_{i}/4$. On this interval $\mathcal{D}(x,P_{i})\ge P^{\alpha-2}_{i}(x-P_{i})^{2}/8$. Optimizing
the quadratic bounds the supremum by $2\gamma_{j}P^{2-\alpha}_{i}\hat L_{j}(i)^{2}$. Thus conditional expected stability cost is
at most $4\gamma_{j}d^{\alpha}$. For $N\ge1$ telescope using $\mathcal{J}_{1}=0$ and
\[
  \mathcal J_{N+1}\le\sum_{j\le N}\hat L_j(w)+2(F/d)K^{1-\alpha}/\gamma_{N+1}.
\]
The last term is $O(F/\beta_{N})$ since $(K/d)^{1-\alpha}\le e$ and $\beta_{N+1}\ge\beta_{N}/\sqrt{2}$.

For the alternative rule at $K\le2d$ the estimate is unbiased for shifted, halved losses. Only
coordinate $i=I_{j}$ contributes to the stability bound, and nonnegativity of the estimate restricts the
supremum to $x\le P_{i}$. The second derivative of $-\sqrt{jx}$ there is at least $\sqrt{j}/(4P^{3/2}_{i})$, giving stability
cost at most $2P^{3/2}_{i}\hat L_{j}(i)^{2}/\sqrt{j}$. Its conditional expectation is at most $4\sum_{i}\sqrt{P_{i}}/\sqrt{j}\le4\sqrt{K/j}$ by
$Q_{j}\ge P_{j}/2$. The terminal penalty is at most $\sqrt{K(N+1)}$. Undoing the shift doubles the regret
bound.

The difference between sampling from $Q_{j}$ and $P_{j}$ costs at most $4\beta_{j}$ per activation. Since
$\sum_{j\le N}\beta_{j}\le\sqrt{FN}/2$, either rule yields expected active regret $O(F+\sqrt{F\E[N]})$, using zero cost
when $N=0$. A best fixed arm can be taken at a vertex, so adding inactive regret and using $N\le T$
proves $O(\sqrt{FT})$ for $T\ge F$, and $2T$ suffices otherwise.

\textbf{Wrong incumbents.} Put $D=\sum_{t}\delta_{t}$ and take $\beta_{N}=\beta_{1}$ if $N=0$. Two cases of \eqref{eq:8} follow
directly from $N\le T$. If $m<T^{-1/2}$, then $C_{v}/m^{2}\ge T$. If $L_{v}>2/m$, the geometric argument in
Appendix~\ref{sec:C.1} gives $D\ge mT/2$ on every path. Hence suppose $m\ge T^{-1/2}$ and $L_{v}\le2/m$.

For any other vertex $w$, project the global loss increment onto $u_{vw}$. On activation $k$ this increment,
zero on branches other than the global design, has conditional mean $\langle u_{vw},\ell_{t}\rangle$, second moment at most
$d/\beta_{k}$ and centered magnitude at most $2d/\beta_{k}$. For each deterministic $1\le n\le T$ set $\lambda=m\beta_{n}/(8d)$.
The exponential of minus $\lambda$ times the centered sum, with $\lambda^{2}d/\beta_{n}$ subtracted from its exponent per
activation, is a supermartingale up to activation $n$, since $e^{-x}\le1-x+x^{2}$ for $|x|\le1$ and its factor
is one on inactive rounds. Stop there or at the horizon, and let $\iota=\log(8KT^{3})$. The predictable
sum is at least $mn-D$ and $\lambda dn/\beta_{n}=mn/8$, so by Markov's inequality the probability that $n$
activations occur and the projected sum falls below $7mn/8-D-\iota/\lambda$ is at most $e^{-\iota}$. A union over
$n,w$ shows that, except with probability $1/(8T^{2})$, the number of activations with $c\ne v$ is at most
\[
  1+2D/m+16d\iota/(m^{2}\beta_{N}),
\]
since larger previous counts give positive projections against every competitor and each activation
has a distinct previous count.

\textbf{Correct incumbents.} To prove \eqref{eq:7}, work in row $v$ with $p=p_{v}$ and condition on the history
and activation. Because the conditional raw increment of each score has mean $H\langle u_{i},\ell_{t}\rangle$, the
normalization $\Gamma$ yields
\[
  \begin{aligned}\sum_i\psi_i\E_t^{\rm act}[\zeta_i]&\ge\eta_j(m-\delta_t),\\\sum_i\psi_i\E_t^{\rm act}[\zeta_i^2]&\le\frac{d\eta_j^2}{\beta_j\Gamma^2}\left(\sum_{\tau_i\le1}\psi_i\tau_i^2+\sum_{\tau_i>1}\psi_i\tau_i\right)\le\frac{ed\eta_j^2}{\beta_j}.\end{aligned}
\]
The second line uses the global projected second moment at most $d$, the directed second moment at
most one and $\Gamma\ge1/e$. Let $z^{\prime}$ be the value of $z$ after the update. The floor can only decrease $(z/z^{\prime})^{p}$.
For $|x|\le e/(4p)$, Bernoulli's inequality $(1+x)^{p}\ge1+px$ gives
\[
  (1+x)^{-p}\le\frac1{1+px}=1-px+\frac{p^2x^2}{1+px}\le1-px+4p^2x^2,
\]
since $1+px\ge1-e/4>1/4$. Thus
\[
  \E_t^{\rm act}[(z/z')^p]\le\sum_i\psi_i\E_t^{\rm act}[(1+\zeta_i)^{-p}]\le\exp\{-p\eta_j(m-\delta_t-4epd\eta_j/\beta_j)\}.
\]

For each deterministic starting index $k\le T$, multiply the ratios $(z/z^{\prime})^{p}$, each divided by the
last exponential, over correct activations $j\ge k$. These products are nonnegative supermartingales
over rounds. By Markov's inequality and a union bound, all terminal products are at most $(2T)^{4}$
except with probability $T(2T)^{-4}$. Give the correct row its initial value before the first visit as well.
Each score gains at most $qH+1/(T^{2}L_{v})\le2$ in conditional expectation per round, so except
with probability $(2T)^{-4}$ the terminal arithmetic mean of this row is at most $(2T)^{4}(1+2T)$. Since
$r_{v}\ge d$, the power-mean inequality bounds the terminal $z$ by this mean, while the floor ensures
$z\ge(d/r_{v})^{1/p}/(T^{2}L_{v})\ge1/(eT^{2}L_{v})$ throughout. Therefore every suffix has log growth at most
$O(\log(2T))$, using $L_{v}\le2/m\le2\sqrt{T}$.

When $N\ge1$, choose $k=\lfloor N/2\rfloor+1$. On this suffix $\eta_{N}\le\eta_{j}\le2\eta_{N}$ for row $v$ and
$\beta_{j}\ge\beta_{N}$. If fewer than $N/4$ suffix activations are correct, the bound for wrong incumbents controls
$N$. Otherwise, if $8epd\eta_{N}/\beta_{N}>m/2$, the upper bound $\eta_{N}\le\sqrt{\beta_{N}\log(2T)/(pdN)}/4$ gives
$N=O(pd\log(2T)/(m^{2}\beta_{N}))$. In the remaining case each correct activation in the suffix has
$4epd\eta_{j}/\beta_{j}\le m/2$. Taking logs of its product bound, summing the drift and dividing by $p$ gives
\[
  mN\eta_{N}/8\le O(\log(2T))+2\eta_{N}D.
\]
Substitution of $1/\eta_{N}\le64\max\{pd/\beta_{N},\sqrt{pdN/(\beta_{N}\log(2T))}\}$ and absorption of the square-root
term give $N=O(pd\log(2T)/(m^{2}\beta_{N})+D/m)$. Together with the bound on wrong activations this
yields
\[
  N=O\left(\frac{C_v}{m^2\beta_N}+\frac Dm\right)
\]
except with probability at most $1/(8T^{2})+(T+1)(2T)^{-4}\le T^{-2}$. Since $1/\beta_{N}\le4(1+\sqrt{N/F})$,
absorb $N/2$ using Young's inequality. Using $\E[D]=B_{T}(v,m)$ and allowing at most $1/T$ from
failure gives
\[
  \E[N]=O\left(\frac{C_v}{m^2}+\frac{C_v^2}{m^4F}+\frac{B_T}m\right).
\]
Since $\log(K/d)\le\log(2KT)$ and $C_{v}\ge d$, we have $F\le2C_{v}$. Substituting into the active regret
bound proves Proposition~\ref{res:11}. $\square$

\subsection{Minimax regret}\label{sec:D.3}

\textit{Proof of Theorem~\ref{res:1} and Corollary~\ref{res:2}.} \textbf{A low-margin prefix.} For any $K\ge d+1$, start with
$\{0,e_{1},\ldots,e_{d}\}$ and add $K-d-1$ distinct points strictly between $0$ and $e_{1}$. The simplex and its
simple vertices are unchanged. Its atomic gauge is $\ell_{1}$. Let $n=n_{b}\ge1$ and $\sigma=\min\{1,\sqrt{d/n}\}/8$.
In environment $j$ use losses $-\sigma e_{j}$ during the prefix of length $n$ and $-2me_{j}$ afterward, with binary
feedback. For $d\ge2$ and $m\le1/2$ the optimum is always $e_{j}$ and the two margins are $\sigma/2$ and $m$.
Indeed $\| a-e_{j}\|_{1}\le2(1-\langle a,e_{j}\rangle)$ for every arm, with equality at a different basis arm. Hence
$B_{T}=n(m-\sigma/2)_{+}\le b$. The suffix can only add regret.

Let $x_{tj}=\langle x_{t},e_{j}\rangle$, and let $\E_{0}$ and $\E_{j}$ refer to zero loss on the prefix and to environment $j$.
Relative entropy from the former to the latter is at most $\sigma^{2}\E_{0}[\sum_{t\le n}x^{2}_{tj}]$, by the chain rule and
$-^{1}_{2}\log(1-x^{2})\le x^{2}$ for $|x|\le1/2$. Apply Pinsker's inequality to $n^{-1}\sum_{t\le n}x_{tj}\in[0,1]$, average over $j$ and
use $\sum_{j}x^{2}_{tj}\le\sum_{j}x_{tj}\le1$. This yields
\[
  \frac1d\sum_{j=1}^d\E_j\left[\frac1n\sum_{t\le n}x_{tj}\right]\le\frac1d+\sigma\sqrt{\frac n{2d}}\le\frac34.
\]
Some instance incurs at least $n\sigma/4=\min\{n,\sqrt{dn}\}/32$ regret. The argument covers randomized
policies that know $m,b$.

\textbf{Every horizon.} Specialize to $K=2d$, $0<m\le1/32$ and $T\ge1$. Every vertex has
$r_{v}\le K-1=2d-1$, so $p_{v}=1$. Also $F=2d$ and $C_{v}=d\log(4dT)+d\log(2T)\le6d\log(dT)$
because $d\ge2$. Substituting $B_{T}(v,m)\le b$ in the two bounds of Proposition~\ref{res:11} and taking the
smaller one gives the upper bound in \eqref{eq:4}. For the lower bound, Lemma~\ref{res:7} with the added zero arm
has $B_{T}=0$ and gives regret at least
\[
  \frac{d-1}{144m^2}\log\left(1+\frac{27Tm^4}{d-1}\right)\ge\frac d{288m^2}\log\left(1+\frac{Tm^4}d\right),
\]
since $d-1\ge d/2$. If $n\ge1$, the prefix construction gives at least $\min\{n,\sqrt{dn}\}/32$, and this term
vanishes if $n=0$. The class ranges over action sets, so the supremum is at least half the sum of the
two bounds. In both instances the vertex is simple and the losses are oblivious, so the conclusion
holds also if the budget is required uniformly over policies. This proves Theorem~\ref{res:1}.

\textbf{Long horizons.} Let $T\ge(d/m^{4})^{2}$. Then $Tm^{4}/d\ge\sqrt{T}$ and $\log(dT)\le2\log T$, so both
logarithmic terms are of order $dm^{-2}\log T$. Put $\bar b=\min\{T,b/m\}$. If $\bar b\ge d$, then $n\ge d$ and
$n\ge\bar b/2$, so $\min\{n,\sqrt{dn}\}=\sqrt{dn}\ge\sqrt{d\bar b/2}$. If $\bar b<d$, then $\sqrt{d\bar b}<d$ is dominated by the
logarithmic term. This proves Corollary~\ref{res:2}. $\square$

\subsection{Minimax regret at every horizon}\label{sec:D.4}
Theorem~\ref{res:1} determines the order of the minimax regret when $T\ge(d/m^4)^2$. At shorter horizons its
lower bound is loose, because a margin that the learner cannot resolve in $T$ rounds cannot lower the regret.
The next corollary makes this precise.

\begin{corollary}[Minimax regret at every horizon]\label{res:horizon}
In the setting of Theorem~\ref{res:1}, put $m_T=\max\{m,\min\{1/32,(d/T)^{1/4}\}\}$. There are universal
constants $c_1,c_2>0$ such that the minimax regret $\mathcal M_T=\inf_{\text{policies}}\sup_{\text{sets, laws}}R_T$ satisfies
\[
  \begin{aligned}\mathcal M_T&\ge c_1\left[\frac d{m_T^2}\log\left(1+\frac{Tm_T^4}d\right)+\min\{n_b,\sqrt{dn_b}\}\right],\\\mathcal M_T&\le c_2\min\left\{T,\sqrt{dT},\frac d{m^2}\log(dT)+\sqrt{d\min\{T,b/m\}}\right\}.\end{aligned}
\]
In particular, if $T\le d/m^4$, the minimax regret is of order $\min\{T,\sqrt{dT}\}$ for every budget $b$.
\end{corollary}

At such horizons the margin cannot be resolved, so neither the margin nor the budget changes the rate. With
Corollary~\ref{res:2}, the order is known outside the window $d/m^4<T<(d/m^4)^2$. Inside this window
$m_T=m$, and the two zero-budget terms differ by at most the factor $\log(dT)/\log(1+Tm^4/d)$. Closing this
gap requires an upper bound with $\log(1+Tm^4/d)$ in place of $\log(dT)$ for a learner that does not know $m$.

\textit{Proof of Corollary~\ref{res:horizon}.} A law protected at margin $m'\ge m$ is also protected at margin $m$,
so its budget $B_{T}(v,m)$ is zero. Hence Lemma~\ref{res:7} with the zero arm applies at every $m'\in[m,1/32]$,
and we use it at $m'=m_T$, which lies in this interval. As in Appendix~\ref{sec:D.3}, it gives regret at least
$d\log(1+Tm_T^4/d)/(288m_T^2)$. The excursion instance of Appendix~\ref{sec:D.3} is unchanged, and the
supremum is again at least half the sum of the two bounds. For the upper bound, every regret is at most $2T$.
Proposition~\ref{res:11} with $F=2d$ gives $O(\sqrt{dT})$, and Theorem~\ref{res:1} gives the third term.

Now let $T\le d/m^4$. If $T\ge32^4d$, then $m\le(d/T)^{1/4}\le1/32$, so $m_T=(d/T)^{1/4}$ and
$Tm_T^4/d=1$. The lower bound is then at least $c_1\sqrt{dT}\log2$, and $\sqrt{dT}\le T$ because $T\ge d$. If
$T<32^4d$, then $m_T=1/32$ and $y=T/(32^4d)<1$. Since $\log(1+y)\ge y/2$ on $[0,1]$, the lower bound is at
least $1024c_1d\,y/2=c_1T/2048$. In both cases the lower bound is at least a constant times $\min\{T,\sqrt{dT}\}$,
and the upper bound is at most $c_2\min\{T,\sqrt{dT}\}$. $\square$

\subsection{Corrupted stochastic losses}\label{sec:D.5}
Guarantees for corrupted losses are usually stated with a reference loss $\theta$ and the total corruption
$C_{T}=\sum_{t\le T}\|\ell_{t}-\theta\|_{\A}$ \citep{lee2021,he2022,zhaoTan2026}. This subsection restates
Theorem~\ref{res:1} in these terms. The key step shows that only corruption beyond half the margin enters the
cone deficit.

\begin{lemma}[Excess corruption]\label{res:excess}
Let $\theta$ have unique minimizer $x^*$ and margin $\rho$ as in \eqref{eq:5}, and let $0<m\le\rho$. In every
round, the deficit \eqref{eq:3} at $v=x^*$ satisfies $\delta_{t}\le(\|\ell_{t}-\theta\|_{\A}-(\rho-m))_+$. Consequently,
\[
  B_{T}(x^*,\rho/2)\le\E[C_T^{\rho}]\le\E[C_{T}],\qquad C_T^{\rho}=\sum_{t\le T}\left(\|\ell_{t}-\theta\|_{\A}-\rho/2\right)_+.
\]
\end{lemma}

The lemma extends the second part of Lemma~\ref{res:3}, which is the case of zero deficit.

\textit{Proof of Lemma~\ref{res:excess}.} Fix $a\ne x^*$, and write $g=\|a-x^*\|_{\A,*}$ and $\kappa_{t}=\|\ell_{t}-\theta\|_{\A}$.
Writing $a-x^*=\sum_{a'}\omega_{a'}a'$ with $\sum_{a'}|\omega_{a'}|=g$ gives $|\langle a-x^*,\ell_{t}-\theta\rangle|\le g\kappa_{t}$. By
\eqref{eq:5}, $\Delta_{a}\ge\rho g$. Therefore
\[
  \langle a-x^*,\ell_{t}\rangle=\Delta_{a}+\langle a-x^*,\ell_{t}-\theta\rangle\ge g(\rho-\kappa_{t}),
\]
so $m-\langle a-x^*,\ell_{t}\rangle/g\le\kappa_{t}-(\rho-m)$. Taking the positive part and the maximum over $a\ne x^*$
proves the first claim. The second follows at $m=\rho/2$ and from $\E[\sum_{t}\delta_{t}]=B_{T}(x^*,\rho/2)$. $\square$

\begin{corollary}[Corrupted stochastic losses]\label{res:corruption}
Let $\theta$ satisfy $\|\theta\|_{\A}\le1$ and have unique minimizer $x^*$ with margin $\rho$. Given only the
geometry and $T$, Algorithm~\ref{alg:3} satisfies, for every predictable law,
\begin{equation}\label{eq:corruption}
  R_T=O\left(\min\left\{\sqrt{FT},\frac{C_{x^*}}{\rho^2}+\sqrt{\frac{F\,\E[C_T^{\rho}]}{\rho}}\right\}\right),
\end{equation}
with $F$ and $C_{x^*}$ as in Proposition~\ref{res:11}. Moreover, let $d\ge2$, $K=2d$, $0<\rho\le1/32$, $c\ge0$ and
$T\ge(d/\rho^{4})^{2}$. Take the infimum over policies given the action set and $T$, and the supremum over
full-dimensional $K$-arm sets, reference losses with $\|\theta\|_{\A}\le1$ and margin at least $\rho$, and predictable
laws with $\E[C_{T}]\le c$. Then the minimax regret is of order
\[
  \frac d{\rho^2}\log T+\sqrt{d\min\{T,c/\rho\}}.
\]
The lower bound holds even with oblivious losses, binary feedback and $C_{T}\le c$ almost surely.
\end{corollary}

\textbf{Comparison with prior bounds.} Three features distinguish \eqref{eq:corruption}. First, corruption costs
regret only beyond $\rho/2$ in each round. Second, the corruption term depends on the margin.
\citet{zhaoTan2026} prove that every policy suffers regret of order $\min\{\sqrt T,\sqrt{C/\rho}\}$ on some
instances, with $\rho$ their sharpness modulus, which coincides with \eqref{eq:5} on a polytope. The term
$\sqrt{FC/\rho}$ matches this dependence on $C$ and $\rho$, and Corollary~\ref{res:corruption} shows that the
remaining factor $\sqrt d$ is necessary for $K=2d$. Their upper bound has the corruption term
$O(\sqrt{d\log K}\,\Delta_{\min}^{-129/256}\sqrt C)$, and they note a remaining gap of $\Delta_{\min}^{-1/256}$. Since
$g_{ax^*}\le2$ gives $\rho\ge\Delta_{\min}/2$, the term here is $O(\sqrt{FC/\Delta_{\min}})$, without this gap. Third, the
corruption term contains no factor $\log T$. For multi-armed bandits with $N$ arms and gap $\Delta$, under
corruption chosen after the sampling law and before the arm, \citet{itoCorruption2021} proves a lower bound
of order $\min\{N/\Delta+\sqrt{CN/\Delta},\sqrt{NT}\}$. Tsallis-INF \citep{zimmert2021} matches its corruption term up to
a factor $\sqrt{\log T}$. The price of these improvements is the zero-corruption term. It scales as $\rho^{-2}$ and
can exceed $\mathcal G^*\log T$ by a factor of order $1/\rho$, for example when every gap is of order $\rho$.

\textit{Proof of Corollary~\ref{res:corruption}.} The proof applies Proposition~\ref{res:11} at the reference vertex
with half the margin, and reuses the two instances of Appendix~\ref{sec:D.3} with $m=\rho$. A unique minimizer
of a linear function over $\A$ is a vertex, and $\rho\le\|\theta\|_{\A}\le1$ because $\Delta_{a}\le g_{ax^*}\|\theta\|_{\A}$. Hence
Proposition~\ref{res:11} applies at $(v,m)=(x^*,\rho/2)$. Lemma~\ref{res:excess} bounds $B_{T}(x^*,\rho/2)$ by
$\E[C_T^{\rho}]$, which gives \eqref{eq:corruption}. If the margin of $\theta$ is some $\rho'\ge\rho$, the lemma with margin
$\rho'$ and $m=\rho/2$ gives $\delta_{t}\le(\|\ell_{t}-\theta\|_{\A}-\rho/2)_+$, so the same bound holds.

For the upper bound in the minimax statement, take $K=2d$. As in Appendix~\ref{sec:D.3}, $F=2d$ and
$C_{x^*}\le6d\log(dT)\le12d\log T$, since $T\ge(d/\rho^{4})^{2}$ gives $d\le\sqrt T$. Also $\E[C_T^{\rho}]\le c$. If $c/\rho\ge T$,
the first term of the minimum in \eqref{eq:corruption} is at most $\sqrt{2dT}$. This proves the upper bound.

For the lower bound, take $m=\rho$ in both instances of Appendix~\ref{sec:D.3}. In the stationary instance of
Lemma~\ref{res:7}, the loss of each law serves as $\theta$. It has margin exactly $\rho$, means in $[-1/2,1/2]$ and
$C_{T}=0$. Since $T\rho^{4}/d\ge\sqrt T$, its regret is at least $d\log T/(576\rho^2)$. In the excursion instance, put
$\theta=-2\rho e_j$. Its margin is $\rho$, attained at the other basis arms, and $\|\theta\|_{\A}=2\rho\le1$. In the prefix,
$\ell_{t}-\theta=(2\rho-\sigma)e_{j}$, so $\|\ell_{t}-\theta\|_{\A}=|2\rho-\sigma|$, and $\ell_{t}=\theta$ afterward.

Suppose first that $c\ge d/(64\rho)$, and let $n=\min\{T,\lfloor c/(2\rho)\rfloor\}$. Since $\rho\le1/32$, both $T$ and
$c/(2\rho)-1$ are at least $d/(256\rho^2)\ge4d$. Hence $n\ge d/(256\rho^2)$, so $\sigma=\sqrt{d/n}/8\le2\rho$ and
$C_{T}=n(2\rho-\sigma)\le2\rho n\le c$. The prefix bound gives regret at least $\sqrt{dn}/32$, and
$n\ge\min\{T,c/(4\rho)\}$. If instead $c<d/(64\rho)$, then $\sqrt{dc/\rho}<d/(8\rho)$, and the stationary term
dominates. As in Appendix~\ref{sec:D.3}, the supremum is at least half the sum of the two bounds, which proves the
lower bound. $\square$
\section{The price of recovery and the excursion lower bound}\label{sec:E}

\subsection{The degree penalty for uniform recovery}\label{sec:E.1}
We prove a finite-horizon version of the argument in Section~\ref{sec:6}.

\begin{lemma}[Finite-horizon cost of recovery]\label{res:17}
Fix $0<m\le1/64$ and integers $h\ge256$, $J\ge1$.
Define
\[
  M=2h+\lfloor e^{h/2048}\rfloor,d=Jh+1,r=JM,K=2r+1.
\]
Write $F=d\max\{2,\log(K/d)\}$. There is a full-dimensional $K$-arm set and a stationary binaryfeedback law on it with optimum $v_{0}$ of degree $r$ and $B_{T}(v_{0},m)=0$, both independent of the policy
and horizon. Fix $T\ge1$ and $\bar R,c_{0}\ge0$. Suppose a possibly randomized policy guarantees
\[
  R_{T}\le\bar R+c_{0}\sqrt{FB_{T}(v,m)/m}
\]
for every vertex $v$ and every predictable binary-feedback law on this set. Set
\[
  s_{0}=\lceil\max\{1,2\bar R/m^{2},12c^{2}_{0}F/m^{4}\}\rceil.
\]
On the stationary law its regret satisfies
\[
  R_T\ge\frac{J(\log M)^2}{32768m^2}\max\{0,\lfloor\log_5(T/s_0)\rfloor\}.
\]
\end{lemma}

\textit{Proof of Lemma~\ref{res:17}.} In each of $J$ orthogonal blocks of dimension $h$ choose a code of $M$ unit
vectors with pairwise inner products at most $1/16$. Include the signed coordinate vectors, and add
$\lfloor e^{h/2048}\rfloor$ independent uniform sign vectors scaled by $1/\sqrt{h}$. Their inner products with the axes are
at most $1/16$. For each pair of random vectors the probability of exceeding $1/16$ is at most $e^{-h/512}$
by Hoeffding's inequality. A union bound gives existence. Write $\mathcal{U}$ for the union of these codes and
use the arms
\[
  v_{0}=(1,0),a_{u}=(1-8m^{2},mu),a^{\prime}_{u}=(0,u),u\in\mathcal{U}.
\]
The signed axes and $v_{0}$ give full dimension. Intersect the cone of displacements at $v_{0}$ with the
hyperplane of first coordinate $-1$. In the remaining coordinates, the section is the convex hull of
$u/(8m)$ and $u$ over $u\in\mathcal{U}$. Each $u/(8m)$ uniquely maximizes the functional with direction $u$. The
unscaled points are interior because the scaled hull contains zero in its interior and $8m<1$. Thus $v_{0}$
has degree $r$.

The stationary null law uses $\theta^{0}=(-1/4,0)$. Binary feedback has $\Pr[y_{t}=y|x_{t},\ell_{t}]= (1+y\langle x_{t},\ell_{t}\rangle)/2$. The null gaps at $a_{u},a^{\prime}_{u}$ are $2m^{2},1/4$. Every arm projects onto the last coordinates
with Euclidean norm at most one, and $a_{u}-v_{0}=-8m^{2}v_{0}+ma^{\prime}_{u}$, so $m\le g_{v_0a_u}\le8m^{2}+m$. Since
all gauge distances are at most two, $v_{0}$ is protected at margin $m$.

\textbf{A switch in one block.} Fix a block and an interval $(s,5s]$ with $s\ge s_{0}$ and $5s\le T$. For each
codeword $u$ in the block, use the null law up to time $s$. Start the interval with a uniform prior
$\Pi_{u'}=1/M$ over the block. At each step, let $\mu=\sum_{u'}\Pi_{u'} u^{\prime}$ be the posterior mean before the draw,
use
\[
  \theta^{u}=(-1/4,-8m(u-\mu))
\]
as the loss under $u$, and update the posterior from the selected arm and feedback. Once a posterior
mass reaches $M^{-1/2}$, and after the interval, use $\mu=0$ in the same formula. For each fixed $u$ the
recursion depends only on the observed past, so the environment is predictable.

Before stopping, code separation implies
\[
  \|\mu\|_2^2\le1/16+\sum_{u'}\Pi_{u'}^2\le1/16+M^{-1/2}\le1/9.
\]
Thus $a_{u}$ beats $v_{0}$ by at least $(8(1-1/3)-2)m^{2}\ge3m^{2}$ and every other $a_{u'}$ by at least $8m^{2}(1- 1/16-2/3)\ge2m^{2}$. The respective gauge distances are at most $m+8m^{2}$ and $2m$. Every $a^{\prime}_{u'}$ has
loss at least $-1/6$, hence gap at least $1/12$. All observation means have magnitude below one. These
inequalities also hold with $\mu=0$, proving protection after the switch. In the prefix only $v_{0}$ beats $a_{u}$,
by $2m^{2}$, at distance at least $m$. Consequently $B_{T}(a_{u},m)\le3ms$ and the hypothesized guarantee
gives $R_{T}\le m^{2}s$ for each fixed alternative.

\textbf{Why the switch is hidden.} Binary probabilities are affine in the mean and $\sum_{u}\Pi_{u}(u-\mu)=0$,
so until stopping the mixture prediction equals the null law at every selected arm. The learner's
action probabilities cancel from the likelihood ratio. Hence the mixture and the null assign the same
probabilities to stopped histories, including the update triggering the stop.

Run this recursion under the null. For arm $x_{t}$ let $\bar x$ be the projection of its last coordinates onto
the chosen block. Start a vector $S$ and a scalar $S^{\mu}$ at zero and, through the stopping update or the
end of the interval, use increments
\[
  \Delta S=\frac{-8my_t\bar x}{1+y_t\langle x_t,\theta^0\rangle},\quad\Delta S^\mu=\langle\mu,\Delta S\rangle.
\]
Both have conditional null mean zero given $x_{t}$. The posterior multiplier at $u$ equals $1+\langle u,\Delta S\rangle- \Delta S^{\mu}$. Since $\log(1+x)\le x$, summing up to the stopped endpoint yields
\[
  \log(M\Pi_{u})\le\langle u,S\rangle-S^{\mu}\le\| S\|_{2}+|S^{\mu}|.
\]
At a stop we must have $\| S\|^{2}_{2}+(S^{\mu})^{2}\ge(\log M)^{2}/8$.

Let $\mathcal{R}_{s}$ denote expected null regret in the interval on arms $a_{u'},a^{\prime}_{u'}$ of this block. The quantity
$\|\bar x\|^{2}_{2}$ is at most four times the null gap on those arms and vanishes elsewhere. The denominator of
$\Delta S$ is at least $3/4$, and $|\Delta S^{\mu}|\le\|\Delta S\|_{2}$. Let $\E_{0},\mathbb{P}_{0}$ refer to the null. Orthogonality of the stopped
martingale increments gives
\[
  \E_{0}[\| S\|^{2}_{2}+(S^{\mu})^{2}]\le1024m^{2}\mathcal{R}_{s}.
\]
If $\mathcal{R}_{s}<(\log M)^{2}/(32768m^{2})$, Markov's inequality bounds the stopping probability by $1/4$. Before
stopping, the conditional probability of playing the hidden $a_{u}$ is at most $M^{-1/2}$. In every round of the
interval the mixture probability of missing $a_{u}$ is therefore at least $(3/4)(1-M^{-1/2})\ge1/2$. Average
the regret of each alternative against its own arm $a_{u}$. The interval contributes at least $4sm^{2}$, the
prefix contributes at least $-2sm^{2}$, and the suffix contributes a nonnegative amount. Some alternative
has $R_{T}\ge2sm^{2}$, a contradiction. Thus $\mathcal{R}_{s}$ is at least the stated threshold in every block. Summing
over blocks and the disjoint intervals starting at $s=5^{j}s_{0}$, $j\ge0$, proves Lemma~\ref{res:17}. $\square$

\textit{Proof of Proposition~\ref{res:13}.} We have $\log M=\Theta(h)$ and $M/(h+1)\le r/d\le M/h$. Hence
$\max\{1,\log(r/d)\}=\Theta(h)$ with absolute constants. It follows that
\[
  J(\log M)^{2}=\Theta(d\max\{1,\log(r/d)\}).
\]
For fixed geometry, margin and $c_{0}$, the assumption $\bar R_{T}=O(\log T)$ gives $\log s_{0}=o(\log T)$. Thus
Lemma~\ref{res:17} gives the claimed lower bound. Taking $J=1$ and then arbitrarily large $h$ rules out a
universal degree-free coefficient.

The same argument applies to a guarantee $R_{T}\le\bar R+c_{0}B_{T}(v,m)/m$ at fixed $m$. Use $s_{0}= \lceil\max\{1,\bar R/m^{2}\}\rceil$, $k=\lceil5+3c_{0}/m^{2}\rceil$ and intervals $(s,(k+1)s]$. The guarantee under a switch is
at most $m^{2}s+3c_{0}s$, while a block below the threshold would give regret at least $(k-2)m^{2}s$. Thus
the finite-horizon bound holds with logarithm base $k+1$ and this $s_{0}$. At fixed $m,c_{0}$ the number of
intervals is still of order $\log T$ when $\bar R_{T}=O(\log T)$. $\square$

\textbf{Comparison with the stationary benchmark.} On this set $\mathcal{G}^*=(d-1)/(8m^{2})$, so Proposition~\ref{res:13} exceeds $\mathcal{G}^*\log T$ by a factor of order $\max\{1,\log(r/d)\}$. To see this, let $V$ be feasible in \eqref{eq:9}
and let $e_{i}$ be a tail coordinate vector. The arm $a_{e_i}$ has gap $2m^{2}$ and $\langle e_{i},a_{e_i}-v_{0}\rangle=m$, so matrix
Cauchy--Schwarz gives $V_{ii}\ge m^{2}/(2m^{4})=1/(2m^{2})$. Every arm costs at least a quarter of the
squared norm of its last coordinates, so the cost is at least $(d-1)/(8m^{2})$. Masses slightly above
$1/(2m^{2})$ on each $a^{\prime}_{e_i}$ and a large mass on $v_{0}$ are feasible and approach this value.

\subsection{The price of worst-case robustness}\label{sec:E.2}

\textit{Proof of Theorem~\ref{res:14}.} Split the last $Jh$ coordinates into $J$ blocks of size $h$. Let $\mathcal{U}=\{\pm1/\sqrt{h}\}^{h}$ and
$M=2^{h}$. The arms are $v_{0}=(1,0)$ and, for each block and each $u\in\mathcal{U}$, the vector $a_{u}$ with $u$ in that
block and zeros elsewhere. They span $\mathbb{R}^{d}$ and have full-dimensional convex hull, since each block
contains zero in the interior of its cube. The stationary law uses $\theta^{0}=(-\Delta,0)$, so $v_{0}$ is optimal and
every other arm has gap $\Delta$.

\textbf{Benchmark.} Let $V$ be feasible in \eqref{eq:9}. Since $\langle a_{u},a_{u}-v_{0}\rangle=1$, matrix Cauchy--Schwarz gives
$1\le(a^{\top}_{u}Va_{u})\Delta^{2}/2$. The average of $uu^{\top}$ over $\mathcal{U}$ is $I/h$, so the trace of $V$ on each block is at least
$2h/\Delta^{2}$. Each unit of mass on some $a_{u}$ adds one to this trace and costs $\Delta$, hence $\mathcal{G}^*\ge2Jh/\Delta$.
Uniform allocations with mass slightly above $2h/\Delta^{2}$ in every block and a large mass on $v_{0}$ are
feasible, so $\mathcal{G}^*=2(d-1)/\Delta$.

\textbf{A hidden change.} Fix $T$. Let $\bar A\ge0$ be the supremum of $R_{T}$ over predictable binary-feedback
laws on this set, and let $s_{0}=\max\{1,\lceil\bar A/\Delta\rceil\}$. Fix a block and an interval $(s,5s]$ with $s\ge s_{0}$ and
$5s\le T$. The alternative $u\in\mathcal{U}$ uses the null law up to time $s$ and zero loss after time $5s$. Inside the
interval its loss is $-\Delta$ on the first coordinate, $-4\Delta(u-\mu)$ on the block and zero elsewhere, where
$\mu=\sum_{w\in\mathcal{U}}\Pi_{w}w$ is the mean of the posterior $\Pi$ that starts from the uniform prior $\Pi_{w}=1/M$ at
time $s$. Throughout this construction, the posterior is updated after every observation in the interval
and there is no stopping rule. The centering vector is always the current posterior mean, regardless
of the largest posterior mass. All means have magnitude at most $8\Delta\le1/2$.

\textbf{Randomized policies.} The argument applies to every randomized policy, including FTRL algorithms. Represent all randomization of the learner by a seed that is independent of the environment.
Given the seed and the observed history, the current arm is fixed. The posterior is uniform at time $s$
because all alternatives share the law of the prefix. In each round of the interval, $\sum_{w}\Pi_{w}(w-\mu)=0$,
so averaging over the posterior gives the null feedback distribution at the selected arm, and Bayes'
rule gives the posterior update. By induction over rounds and integration over the seed, the history
through time $5s$ under a uniform mixture of the alternatives has the null law.

With $\bar x$ the projection of $x_{t}$ onto the block, the increments
\[
  \Delta S=\frac{-4\Delta y_t\bar x}{1+y_t\langle x_t,\theta^0\rangle},\quad\Delta S^\mu=\langle\mu,\Delta S\rangle
\]
have null mean zero given the past. The update multiplies $\Pi_{w}$ by $1+\langle w,\Delta S\rangle-\Delta S^{\mu}$, so
$\log(M\Pi_{w})\le\langle w,S\rangle-S^{\mu}$ for every $w\in\mathcal{U}$.

\textbf{Information and the posterior mean.} Let $\mathcal{R}_{s}$ be the expected null regret in the interval on the
arms of the block. Then $\mathcal{R}_{s}$ is $\Delta$ times the expected sum of $\|\bar x\|^{2}_{2}$, and orthogonality of martingale
increments gives
\[
  \E_0[\|S\|_2^2]\le\frac{16\Delta^2}{1-\Delta^2}\cdot\frac{\mathcal R_s}{\Delta}\le17\Delta\mathcal R_s
\]
at every time in the interval. For any $z\in\mathbb{R}^{h}$, Jensen's inequality and $\log\cosh x\le x^{2}/2$ give
\[
  \sum_w\Pi_w\log(M\Pi_w)\ge\langle z,\mu\rangle-\log\left(\frac1M\sum_w e^{\langle z,w\rangle}\right)\ge\langle z,\mu\rangle-\frac{\|z\|_2^2}{2h}.
\]
At $z=h\mu$ the right side is $h\|\mu\|^{2}_{2}/2$. Averaging the bound on $\log(M\Pi_{w})$ under $\Pi$ and then under
the null, where $S^{\mu}$ has mean zero, yields
\[
  \frac h2\E_0[\|\mu\|_2^2]\le\E_0[\langle\mu,S\rangle]\le\sqrt{\E_0[\|\mu\|_2^2]\E_0[\|S\|_2^2]},\quad\text{so}\quad\E_0[\|\mu\|_2^2]\le\frac{68\Delta\mathcal R_s}{h^2}.
\]

\textbf{Cost of a missed change.} Compare the learner with the fixed arm $a_{u}$ under alternative $u$, and
average over $u$. In each round of the interval the averaged loss of the learner is its null loss, at least
$-\Delta$. The averaged loss of $a_{u}$ given the past is $-4\Delta\sum_{u}\Pi_{u}\langle u,u-\mu\rangle=-4\Delta(1-\|\mu\|^{2}_{2})$. The
prefix contributes at least $-\Delta s$ and the rounds after $5s$ contribute zero. Hence
\[
  \bar A\ge-\Delta s+4s\Delta\left(3-\frac{272\Delta\mathcal R_s}{h^2}\right)=\Delta s\left(11-\frac{1088\Delta\mathcal R_s}{h^2}\right).
\]
Since $\bar A\le\Delta s$, this forces $\mathcal{R}_{s}\ge h^{2}/(128\Delta)$.

\textbf{Summation.} The null law is the same for every block and interval, so the bounds add over the $J$
blocks and the disjoint intervals starting at $s=5^{j}s_{0}$, $j\ge0$:
\[
  R_T\ge\frac{Jh^2}{128\Delta}\max\{0,\lfloor\log_5(T/s_0)\rfloor\}=\frac h{256}\mathcal G^*\max\{0,\lfloor\log_5(T/s_0)\rfloor\}.
\]
If $\bar A\le T^{1/2+o(1)}$, the number of intervals is at least $(1/2-o(1))\log_{5}T$. Finally $K\le1+4^{h}\le2^{3h}$
gives $h\ge\log K/(3\log2)$, which proves the claim with $c=1/(1536\log2\log5)$. $\square$

\subsection{Excursion lower bound for general cardinalities}\label{sec:E.3}

\textit{Proof of Proposition~\ref{res:12}.} Let $n=n_{b}\ge1$. The action set below is fixed before the policy, which may
know $m,b,T$.

For $\log(K/d)<256$, we have $F\le256d$. The padded simplex in Appendix~\ref{sec:D.3} gives regret at
least $\min\{n,\sqrt{dn}\}/32$ and deficit at most $mn$.

Otherwise let $h=\lfloor\log(K/d)\rfloor$ and $J=\lfloor d/h\rfloor$. Use the $J$ orthogonal codes above as the arms
themselves, with one positive coordinate vector in each unused dimension. The number so far is at
most $2d+Je^{h/2048}\le K$. Add distinct positive multiples of the first coordinate vector of norm at
most $1/4$ to reach $K$. The signed axes in the blocks put zero in the affine hull, so these arms affinely
span the space. Here $J(\log M)^{2}=\Theta(F)$ since $h\le d$.

Under a zero-mean null on the first $n$ rounds, some block receives expected squared projection
mass at most $n/J$, as every arm has Euclidean norm at most one. For each hidden codeword $u$ in
that block use the same posterior recursion and stopping rule, with prefix loss
\[
  \ell_t=-\sigma(u-\mu),\qquad\sigma=\min\left\{\frac14,\frac{\sqrt J\log M}{16\sqrt n}\right\}.
\]
In the stopped likelihood argument $\Delta S=-\sigma y_{t}\bar x$. Thus
\[
  \E_0[\|S\|_2^2+(S^\mu)^2]\le2\sigma^2 n/J,\quad\mathbb P_0[\text{stop}]\le\frac{16\sigma^2n}{J(\log M)^2}\le\frac1{16}.
\]
As above, every prefix round misses $u$ with mixture probability at least $1/2$. Every miss costs at
least $\sigma/4$. For other code vectors and unused axes this follows from $1-1/16-2/3\ge1/4$, and
for padding arms from $1-1/3-(1+1/3)/4\ge1/4$. All means have magnitude at most one. Use
$\ell_{t}=-4mu$ thereafter. Each other arm has inner product at most $1/4$ with $u$, and all gauge distances
are at most two. The suffix therefore protects $u$ at margin $m$. Each prefix deficit is at most $m$ because
$u$ already minimizes every prefix loss. Some fixed alternative hence has $B_{T}(u,m)\le mn\le b$ and
$R_{T}\ge\sigma n/8$, as required.

Taking $b=mT$ gives $\Omega(\min\{T,\sqrt{FT}\})$ for the unrestricted predictable model. In this construction the losses depend on feedback and the optimum stays fixed. $\square$
\section{Experiments}\label{sec:F}
We test the rates and mechanisms of the theory on controlled synthetic instances.

\subsection{Setting and design}\label{sec:F.1}
\textbf{A freight example.} We consider a scenario in which a shipper sends one load over $S$ legs each day. On each leg, it uses its house
carrier or one of two outside carriers, and it observes only the total cost relative to the all-house plan.
The plans form $\{0,e_{1},e_{2}\}^{S}$, with $K=3^{S}$, $d=2S$ and every vertex simple. An edge swaps the
carrier on one leg. The margin is the smallest normalized price advantage of the best plan, and the
cone deficit accumulates while a promotion or an outage hides that advantage. Carriers that know the
sampling rule and quote before the daily draw are a predictable adversary. One leg with $d$ outside
carriers gives the simplex $\{0,e_{1},\ldots,e_{d}\}$.
\begin{table}[htbp]
\caption{Simulation settings. Defaults are $T=50000$ and 64 replications.}\label{tab:2}
\centering\small
\begin{tabular}{@{}lll@{}}
\toprule Study & Action set & Settings\\\midrule
Drift and masks & Triangle $\A_{.01}$ & $m=.2$, mask amplitude $\xi=.6$\\
Margin sweep & Triangle $\A_{.003}$ & $m=.10,.15,.20,.25$\\
Reversal & Triangle $\A_{.01}$ & 10000 rounds, starting after round 1000\\
Scalar flips & $\{-1,1\}$ & $T=200000$, 5000 flips\\
Matched price & Simplex, $d=4$ & $T=10^5$, $m=.25$, $n\le64000$, 256 replications\\
Hidden advantage & Simplex, $d=4$ & $T=10^5$, $m=.25$, $n\le64000$, 2000 replications\\
Idling & Simplex, $d=2$ & $T=10^4,10^5,10^6,10^7$, $m=.5$\\
Near-duplicate arms & Polygons, $d=2$ & $K=3,9,33,65$, $m=.2$\\
Freight plans & $\{0,e_1,e_2\}^S$ & $S=2,3,4$, $m=.2$\\
\bottomrule\end{tabular}
\end{table}

\textbf{Environments.} Feedback is binary, with $\Pr[y_{t}=1|x_{t},\ell_{t}]=(1+\langle x_{t},\ell_{t}\rangle)/2$. On the triangle
$\A_{\epsilon}$ of Proposition~\ref{res:10}, ordinary drift is $\ell_{t}=(-\lambda_{t},\mu_{t})$ with
\[
  \lambda_{t}=.65+.10y_{t-1}+.05\sin(2\pi t/997),\mu_{t}=.125+.075(2\mathbf{1}\{x_{t-1}=e_{2}\}-1),
\]
$y_{0}=0$ and $x_{0}=e_{1}$. It protects $e_{1}$ at margin $.2$, and the sweep rescales it. The masks of
Proposition~\ref{res:10} set the mean loss of the most probable arm to zero in every round. A reversal inserts
the loss $(-.5,-.55)$, with deficit $.4$ per round. On freight plans and simplices the best carrier on each
leg costs $-m\nu_{t}$ and every other outside carrier $m\nu_{t}$, where $\nu_{t}=1+(1+y_{t-1})/10$ and $y_{0}=-1$.

Two excursions start in round one and last $n$ rounds. Under a matched price ($\nu_{t}=1$) a rival
costs the same as the best carrier, so $B_{T}=mn$. The hidden advantage is the instance behind the
lower bound of Theorem~\ref{res:1} (Appendix~\ref{sec:D.3}): the best carrier leads by $\sqrt{d/n}/8$ for $n$ rounds and by
$2m$ thereafter.

\textbf{Learners.} We run the three algorithms of the paper, with Algorithm~\ref{alg:3} at $K\le2d$, where it uses
arm estimates, and at $\bar\eta=1/64$ unless stated. OFUL \citep{abbasi2011} and INFEX \citep{leeOh2025} represent the deterministic policies of Proposition~\ref{res:10}. No constant is tuned to an
instance.

\textbf{Measures.} We report $R_T=\max_{a\in\A}\E\left[\sum_{t=1}^T\langle x_t-a,\ell_t\rangle\right]$ with the conditional mean loss of the policy averaged over replications.
Parentheses give bootstrap standard errors, and brackets and bands give pointwise 95\% intervals
from 4000 resamples of whole trajectories. Resamples are paired across learners and masks and
repeat every maximum. Added regret is regret with an excursion minus regret without one. Its growth
exponent is the log-log slope over $n\ge4000$.
\begin{table}[htbp]
\caption{Regret on the triangle at $T=50000$, with mean G-design draws under ordinary drift.}\label{tab:3}
\centering\small
\begin{tabular}{@{}lrrrr@{}}
\toprule Learner & Ordinary drift & Positive mask & Negative mask & Draws\\\midrule
Algorithm~\ref{alg:1} & 1116.37 (15.01) & 842.74 (10.53) & 884.51 (11.67) & 3000\\
Algorithm~\ref{alg:2} & 122.71 (4.36) & 84.07 (1.71) & 98.66 (2.69) & 361\\
Algorithm~\ref{alg:3} & 269.21 (8.79) & 337.28 (16.01) & 209.20 (4.64) & 223\\\midrule
OFUL & 43.68 (1.75) & 15455.72 (472.11) & 14544.28 (472.11) & --\\
INFEX & 45.32 (2.01) & 17678.30 (1783.77) & 12325.69 (1784.15) & --\\
\bottomrule\end{tabular}
\end{table}

\subsection{Findings}\label{sec:F.2}
\begin{figure}[!htb]
\centering
\includegraphics[width=\linewidth]{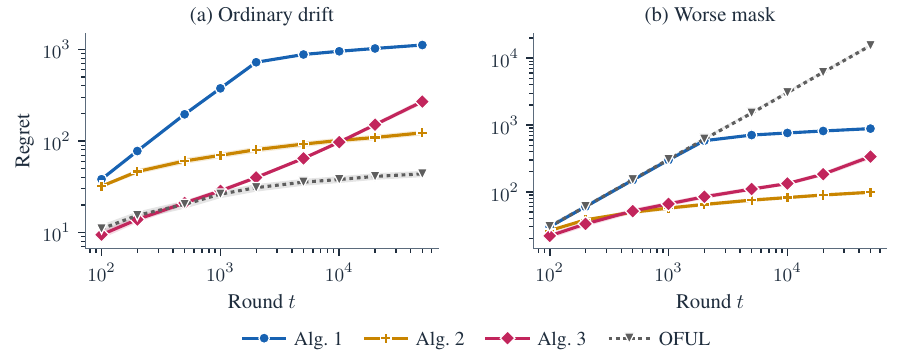}
  \caption{Regret over time on the triangle. The worse mask is the larger of the two mask means.}\label{fig:1}
\end{figure}

\textbf{Finding 1 (Propositions~\ref{res:8} and \ref{res:10}). A schedule the environment can predict yields no information.}
Ordinary drift is the control: OFUL and INFEX learn $e_{1}$ with regret below $50$ (Table~\ref{tab:3}). Under the
masks their larger regrets are $15455.72$ and $17678.30$, above the $\xi T/2=15000$ that Proposition~\ref{res:10}
forces on every deterministic policy. Every arm OFUL plays has mean loss zero in both environments,
so its data carry no evidence about the optimum, and its two regrets sum to $\xi T=30000$, the constant
in the proof. Our algorithms randomize, and all three stay below $900$ under both masks (Figure~\ref{fig:1}).

Predictable probe times are a second weakness. On $\{-1,1\}$, flipping the loss in $2.5\%$ of rounds,
whenever a probe is almost certain, drives the regret of Algorithm~\ref{alg:1} to $190652.58$ and $190000.00$ at
references $-.5$ and $+.5$, the linear growth of Proposition~\ref{res:8}. Algorithm~\ref{alg:2} hides its probes and incurs
$326.80$ and $383.78$.

\textbf{Finding 2 (Proposition~\ref{res:6}). The signal in the design rounds sets the number of tests.} At
guaranteed margins $.10,.15,.20,.25$, Algorithm~\ref{alg:1} averages $10187,5018,3000,2046$ design draws.
Half of these draws play $e_{2}$, which raises its loss in the next round, so the loss averaged over the
design rounds has larger margins $.148,.219,.288,.356$. Draws scale as this margin to the power
$-1.83[-1.86,-1.79]$. Equating $\operatorname{rad}(n,T)$ with the margin predicts $-1.79$, where the second term
of the radius accounts for the difference from $-2$. The sufficient count $\bar n(.2)=30461$ is ten times
the draws used.

\begin{figure}[!htb]
\centering
\includegraphics[width=\linewidth]{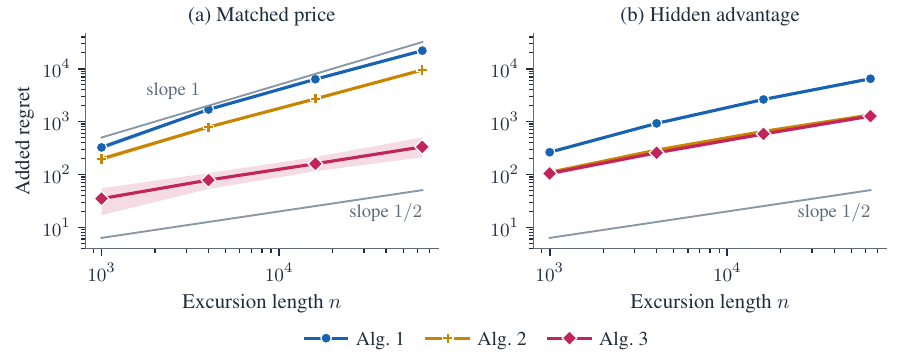}
  \caption{Added regret against excursion length on the simplex with $d=4$.}\label{fig:2}
\end{figure}

\textbf{Finding 3 (Theorem~\ref{res:1} and Propositions~\ref{res:9} and \ref{res:11}). A disruption costs its lost signal, at a rate}
\textbf{set by what the learner does with its probes.} A matched price removes all evidence between the
two best carriers, while each probe of another carrier costs a constant. Algorithms~\ref{alg:1} and \ref{alg:2} draw every
probe for information alone and keep testing, so added regret is nearly linear in $n$, with exponents
$.92$ and $.90$ (Figure~\ref{fig:2}). Algorithm~\ref{alg:3} lets a bandit learner choose most of its probing arms and has
exponent $.52[.37,.66]$. At $n=64000$ it adds $333.0$ against $9479.6$ for Algorithm~\ref{alg:2}. This is the
improvement from $B_{T}/m$ in Proposition~\ref{res:9} to $\sqrt{FB_{T}/m}$ in Proposition~\ref{res:11}.

When the advantage is hidden, Algorithms~\ref{alg:2} and \ref{alg:3} grow with exponents $.55$ and $.58$, near the
$1/2$ of the lower bound in Theorem~\ref{res:1}, and Algorithm~\ref{alg:1} with exponent $.70$.

The average in Algorithm~\ref{alg:1} keeps corrupted samples, which is the exposure $U_{T}$ in Proposition~\ref{res:6}.
After a matched price of 64000 rounds, Algorithm~\ref{alg:1} takes about 25000 further design draws. After
a 10000-round reversal its exposure is $48666$ rounds and its regret $5259.99$, against $2277.43$ for
Algorithm~\ref{alg:2} and $203.47$ for Algorithm~\ref{alg:3}.

\begin{figure}[!htb]
\centering
\includegraphics[width=\linewidth]{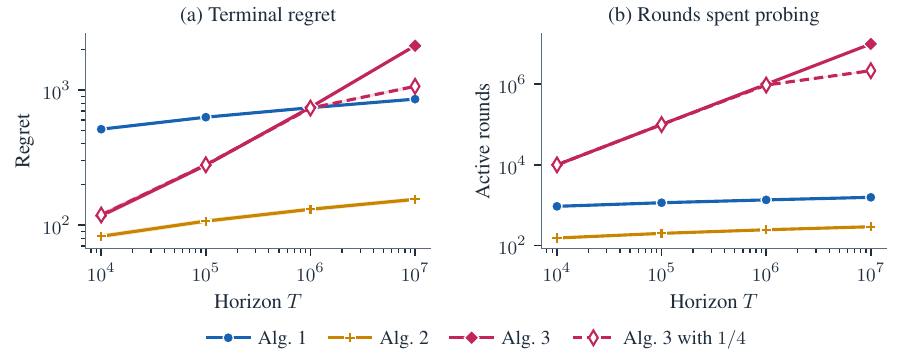}
  \caption{Regret and active rounds against the horizon on the simplex with $d=2$.}\label{fig:3}
\end{figure}

\textbf{Finding 4 (Proposition~\ref{res:11}). Probing stops once the scores are large, and }$\bar\eta$ \textbf{sets when.} Scores
start at $1/(TL_{c})$, and Algorithm~\ref{alg:3} becomes inactive when $z$ reaches order $1/\eta_{j}$. The two phases
follow the two branches of the bound. With $\bar\eta=1/64$, every round is active up to $T=10^{7}$, and
regret follows the $\sqrt{FT}$ branch: from $T=10^{6}$ to $10^{7}$ it grows by a factor $2.9$, near $\sqrt{10}$ (Figure~\ref{fig:3}).
With $\bar\eta=1/4$ the second phase appears: $2.2$ million of the $10$ million rounds are active and the
factor falls to $1.5$. Proposition~\ref{res:11} covers both constants. Expected inactive regret is below $2\times10^{-4}$
in every run. Algorithm~\ref{alg:2} adds about $24$ regret per tenfold increase in $T$, the $\log T$ of Proposition~\ref{res:9}.

\textbf{Finding 5 (Proposition~\ref{res:9}). Testing effort follows dimension.} We fix $d=2$ and add arms close
to $e_{2}$, keeping $m=.2$. A vertex of a polygon has two edges at any $K$, so Algorithm~\ref{alg:2} runs two tests
per incumbent. From $K=3$ to $65$ its regret moves from $122.71$ to $157.94$, a factor $1.29$ against
$1.24$ for the term $\log(2KT)$ in the bound. This sweep is exploratory: we designed it after seeing the
three-arm results.

Each freight leg triples the number of plans and adds two dimensions. The probes of Algorithm~\ref{alg:2}
follow the dimension: $3861$, $6704$ and $9736$ at $d=4,6,8$, or about $1000$ to $1200$ per dimension.
Regret per probe rises from $.38$ to $.81$, since a probe puts a whole plan at risk.

\subsection{Implementation}\label{sec:F.3}
\textbf{Randomization.} Replication $s\ge0$ starts every learner and environment from seed $42+s$. Algorithms~\ref{alg:2} and \ref{alg:3} draw the mixture branch first and then its arm, which gives the joint law of
\eqref{eq:12}.

\textbf{OFUL and INFEX.} OFUL uses ridge one and radius $1+\sqrt{2\log20+\log\det(I+\sum_{s<t}x_{s}x^{\top}_{s})}$.
INFEX plays greedily on the same ridge estimate and takes an OFUL step whenever its count of
such steps is below $\min\{t,\lfloor10\log(e+t)\log\log(e^{e}+t)\rfloor\}$. Both break ties deterministically.

\textbf{Attacks.} Masks target the first index of largest probability. The scalar design is concentrated on
$+1$ with initial incumbent $-1$. The adversary flips the sign of the loss whenever the probe probability
reaches $.99$, and spends unused flips in the final rounds.

\textbf{Geometry.} The triangle and polygons have G-optimal design $(1/2,1/2,0,\ldots,0)$, with second
moment $I/2$. The added polygon arms are $(\sin\vartheta_{j},\cos\vartheta_{j})$ with $\vartheta_{j}=.15j/(K-3)$ for $1\le j\le K-3$. They cost at least $.5(1-\sin.15)+.05\cos.15$ more than $e_{1}$ at atomic distance at most two,
which preserves the margin. For freight plans, linear programs give the gauges and multiplicative
updates give the design. A directed probe ships a single leg with an outside carrier.
\end{document}